\PassOptionsToPackage{unicode}{hyperref}
\PassOptionsToPackage{hyphens}{url}
\documentclass[
  11pt,
]{article}
\usepackage{xcolor}
\usepackage[margin=0.95in]{geometry}
\usepackage{amsmath,amssymb}
\usepackage{iftex}
\ifPDFTeX
  \usepackage[T1]{fontenc}
  \usepackage[utf8]{inputenc}
  \usepackage{textcomp} 
\else 
  \usepackage{unicode-math} 
  \defaultfontfeatures{Scale=MatchLowercase}
  \defaultfontfeatures[\rmfamily]{Ligatures=TeX,Scale=1}
\fi
\usepackage{lmodern}
\ifPDFTeX\else
\fi
\IfFileExists{upquote.sty}{\usepackage{upquote}}{}
\IfFileExists{microtype.sty}{
  \usepackage[]{microtype}
  \UseMicrotypeSet[protrusion]{basicmath} 
}{}
\makeatletter
\@ifundefined{KOMAClassName}{
  \IfFileExists{parskip.sty}{%
    \usepackage{parskip}
  }{
    \setlength{\parindent}{0pt}
    \setlength{\parskip}{6pt plus 2pt minus 1pt}}
}{
  \KOMAoptions{parskip=half}}
\makeatother
\usepackage{longtable,booktabs,array}
\usepackage{calc} 
\usepackage{etoolbox}
\makeatletter
\patchcmd\longtable{\par}{\if@noskipsec\mbox{}\fi\par}{}{}
\makeatother
\IfFileExists{footnotehyper.sty}{\usepackage{footnotehyper}}{\usepackage{footnote}}
\makesavenoteenv{longtable}
\usepackage{graphicx}
\makeatletter
\newsavebox\pandoc@box
\newcommand*\pandocbounded[1]{
  \sbox\pandoc@box{#1}%
  \Gscale@div\@tempa{\textheight}{\dimexpr\ht\pandoc@box+\dp\pandoc@box\relax}%
  \Gscale@div\@tempb{\linewidth}{\wd\pandoc@box}%
  \ifdim\@tempb\p@<\@tempa\p@\let\@tempa\@tempb\fi
  \ifdim\@tempa\p@<\p@\scalebox{\@tempa}{\usebox\pandoc@box}%
  \else\usebox{\pandoc@box}%
  \fi%
}
\def\fps@figure{htbp}
\makeatother
\providecommand{\tightlist}{%
  \setlength{\itemsep}{0pt}\setlength{\parskip}{0pt}}
\usepackage{bookmark}
\IfFileExists{xurl.sty}{\usepackage{xurl}}{} 
\hypersetup{
  pdftitle={When Momentum Becomes Stale: Avoidable Forgetting in Muon at Language Model Data Switches},
  pdfauthor={Yanxi Xu and Geng-Ming Jiang},
  hidelinks,
  pdfcreator={LaTeX via pandoc}}

\title{When Momentum Becomes Stale: Avoidable Forgetting in Muon at
Language Model Data Switches}
\author{Yanxi Xu \qquad Geng-Ming Jiang$^{*}$\\[3pt]Fudan University\\[2pt]\texttt{26213090237@m.fudan.edu.cn}\\[4pt]{\small $^{*}$Corresponding author: \texttt{jianggm@fudan.edu.cn}}}
\date{December 2026}

\begin{document}
\maketitle
\begin{abstract}
Staged pretraining changes the data mixture at known boundaries, but the
optimizer's momentum still summarizes the previous mixture. We study
what this stale momentum does under Muon when a data source is removed.
Its share of the update input decays geometrically, but its effect on
the update lasts far longer: ten updates after a web-to-Python switch at
width 2048 the stale part is about a third of the input yet changes the
update by about the update's full norm, whereas under normalization
alone its effect would stay at its input share. In our main
configuration Muon also forgets the removed web text more than AdamW at
equal progress on code. We trace the persistence to Muon's
orthogonalization: finite Newton--Schulz iteration saturates the
response to strong stale directions, so the stale contribution stays
long while the stale input shrinks, and a proposition for orthogonal
blocks makes both regimes precise. Interventions
support this: in four models, shrinking the stored momentum is
much weaker than shrinking its contribution to the update, and a
pre-registered counterfactual that changes only how fast the stale
contribution's length decays recovers about 60\% of the benefit of
clearing. In practice, clearing only Muon's matrix momentum at the
switch, a known zero-cost operation, lowers endpoint web loss by about
0.13 nats per token without hurting code loss and holds on public
checkpoints from 360M to 7B parameters, most clearly when a source is
removed completely. Lowering $\beta$ from 0.95 to 0.8 at the switch
forgets even less: at no cost on the new source on SmolLM2-360M, and for
0.02 nats in our width-512 model over a whole anneal (under 0.01 if
limited to 100 updates). A smaller learning rate does not reproduce this.
Automatic switch detection failed, so both remedies need a known
boundary. Main claims were pre-registered; Appendix A lists all
decisions, including failures.
\end{abstract}

\section{Introduction}\label{introduction}

Language-model pretraining increasingly runs in stages with different
data mixtures; open recipes, for example, change the mixture sharply for
a final mid-training stage (OLMo et al., 2024). Muon (Jordan et al.,
2024; Liu et al., 2025) is increasingly used to train such models. At a
stage boundary the optimizer's first moment still summarizes the old
data. Prior work on continual pretraining found that keeping or
discarding optimizer state makes little difference after tens of
billions of tokens (Ibrahim et al., 2024). We ask what the stale state
costs over the short horizon that follows a switch, such as an annealing
stage, whether the cost depends on the optimizer, and why. Resetting
optimizer state at a transition is not new (Ibrahim et al., 2024;
Benjamin et al., 2024), and we do not claim it as a method; prior work
on Muon studies its update geometry over a whole task (Section 2). To
our knowledge, three things have not been reported: that for Muon the
stored momentum and its effect on the update decay at very different
rates; that, as a consequence, shrinking the stored momentum is a poor
substitute for removing it; and an estimate, under a pre-registered
counterfactual and with its range, of how much of the benefit of a reset
this saturation accounts for.

We use a stylized two-source schedule, web text $\to$ Python code $\to$ web
text, that removes a source at a known step. A faster learner can look
like a faster forgetter, so we compare the optimizers at equal progress
on the new source as well as after equal numbers of steps. Every
intervention is a branch from the same saved state with the same data
order, and the main claims rest on tests whose criteria were fixed
before the data were seen (Appendix A lists all of them, including the
failed ones).

\textbf{Contributions.}

\begin{enumerate}
\def\labelenumi{\arabic{enumi}.}
\tightlist
\item
  \textbf{A persistent stale effect.} After a switch, Muon's stored
  momentum decays geometrically, but its effect on the update lasts far
  longer than its share of the input. Ten updates after the switch at
  width 2048 the stale part is about a third of the input and changes
  the update by about its full norm; under normalization alone the
  change would stay near the input share, and under exact
  orthogonalization it would be slightly larger still. In our main, wide
  and shallow configuration Muon also forgets the removed source more
  than AdamW at the same code loss (Sections 5.1 and 5.4).
\item
  \textbf{A mathematical account.} Normalization couples the stale and
  live parts, and finite Newton--Schulz iteration saturates the response
  to strong stale directions. A proposition for orthogonal blocks
  separates a linear and a saturated regime, and an exact
  finite-difference identity extends the measurement to real inputs
  (Section 4).
\item
  \textbf{Causal tests.} Shrinking the stored momentum is much weaker
  than shrinking its contribution to the update: halving the first
  leaves 51--63\% of the damage and halving the second 25--30\%, in four
  models (Figure 1c). A pre-registered counterfactual that changes only
  how fast the stale response's length decays recovers about 60\% of the
  clearing benefit at width 2048; other reference decays recover
  49--83\%, so this is an estimate under one counterfactual, not a
  unique share (Section 5.4; Figure 3b).
\item
  \textbf{Application and scope.} Clearing Muon's matrix momentum at a
  known switch lowers endpoint web loss by about 0.13 nats per token
  without hurting code loss and transfers to public checkpoints up to 7B
  parameters. It needs a known boundary, and it helps most when a source
  is removed completely rather than reduced. Lowering $\beta$ at the
  switch is an alternative that forgets less than clearing; over a whole
  anneal it cost some new-source loss at width 512 and none on
  SmolLM2-360M (Sections 5.2--5.6; checklist in Appendix D).
\end{enumerate}

\begin{figure}[htbp]
\centering
\includegraphics[width=\linewidth]{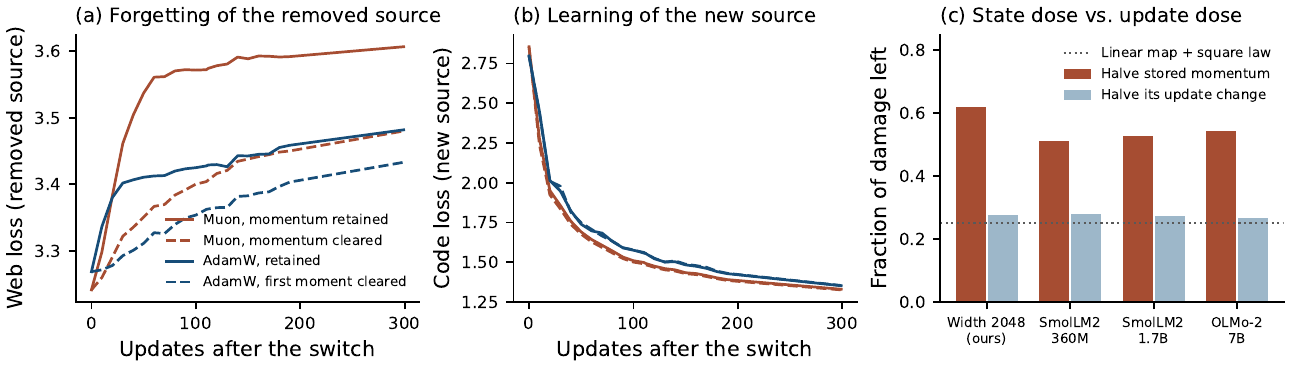}
\caption{Muon's stale momentum at a data switch. (a, b) Web and code loss over the 300-update anneal after web text is removed (width 2048, validation seed 2027). Clearing Muon's matrix momentum removes most of its excess forgetting without slowing learning on code; AdamW is shown for reference. (c) Fraction of the endpoint damage left when the stored momentum is halved at the switch (state dose) or its contribution to the update is halved at every step (update dose), in four models (Table 2). A linear map with the square damage law would leave 0.25 for both.}
\label{fig:curves}
\end{figure}

\section{Related work}\label{related-work}

\textbf{Optimizer state at data transitions.} Ibrahim et al.~(2024,
Appendix A.4) compare keeping and discarding optimizer state after a
Pile-to-SlimPajama transition. The trajectories converge after 40B
tokens under rewarming; we study the short-horizon change in a Muon
update caused by the residual first moment. Benjamin, Pehle, and
Daruwalla (2024, \S{}5.1) test momentum resets in continual classification
with SGD. Topollai and Choromanska (2026) reset optimizer states whose
low-precision storage stalls. Arefin et al.~(2026) time temporary weight
decay at the end of Muon pretraining. Li et al.~(2026) model momentum as
a spectral filter, and Hu et al.~(2026) vary optimizer memory
timescales. None of these separates the stored state from its effect on
the mapped update.

\textbf{Momentum coefficient.} Scheduling momentum is long established
(Sutskever et al., 2013), and Benjamin et al.~(2024) also report that
SGD momentum itself increases forgetting. For Muon, MiniMax (2026)
lowers $\beta$ from 0.95 to 0.8 during on-policy distillation, where the
target distribution moves, and Das et al.~(2026) distil with $\beta=0$.
Graldi et al.~(2026) derive how momentum correlates successive Muon
updates for independent gradients. We compare lowering $\beta$ at a data
switch with clearing the buffer, and report what each costs on the new
source.

\textbf{Muon and forgetting.} Zhao et al.~(2026) switch optimizers
between training stages, and Li, C. et al.~(2026) compare
learning--forgetting frontiers across budgets. Sincari et al.~(2026)
report benefits of Muon for continual LoRA. Liu et al.~(2026) bound task
interference by the spectral norm of each update and argue that Muon
reduces forgetting. Lu et al.~(2026) and Nguyen et al.~(2026) use
Muon-style geometry or stored past directions to constrain continual
updates. These works concern update geometry over a whole task; ours
concerns state carried across a data boundary, and the two views are
compatible.

\textbf{Finite Newton--Schulz iteration.} Li and Tsuchiya (2026) show
that finite iteration smooths the polar map, Magakyan, Parrilo, and
Ozdaglar (2026) identify where five iterations fail to orthonormalize
small singular values, and Do, Dereich, and Jentzen (2026) analyze
errors with general polynomials. Peng et al.~(2026), Roy and Chakraborty
(2026) and Li and Tan (2026) prove convergence for the tuned map, and
Huang (2026) finds final loss is not monotone in polar accuracy. None of
these works compares scaling the input of the map with scaling its
output, which is what our interventions separate.

\section{Preliminaries}\label{preliminaries}

\textbf{Muon.} Muon updates each hidden weight matrix
\(W\in\mathbb{R}^{m\times n}\) separately. Let \(G_t\) be the gradient
of \(W\) at update \(t\), \(M_t\) the momentum buffer after update \(t\)
(so \(M_{t-1}\) is the buffer before it), and \(\eta_t\) the learning
rate at update \(t\). Muon first updates the buffer, then forms a
Nesterov-style input \(X_t\), and finally moves the weights along a
mapped version of that input:
\[\begin{aligned}M_t&=\beta M_{t-1}+(1-\beta)G_t,\\ X_t&=\beta M_t+(1-\beta)G_t,\\ W_{t+1}&=W_t-\eta_t\,c\,\Phi(X_t).\end{aligned}\tag{1}\]
Here \(\beta=0.95\) is the momentum coefficient and
\(c=0.2\sqrt{\max(m,n)}\) rescales the step so that its root mean square
matches a typical AdamW step (decoupled weight decay is omitted). The
map \(\Phi\) is where Muon differs from momentum SGD. Write the singular
value decomposition \(X=U\Sigma V^\top\), where \(U\) and \(V\) have
orthonormal columns and the diagonal matrix \(\Sigma\) holds the
singular values. Then
\[\begin{aligned}\Phi(X)&=U f\big(\Sigma/\lVert X\rVert_F\big)V^\top,\qquad f=p^{\circ 5},\\ p(z)&=3.4445z-4.7750z^3+2.0315z^5.\end{aligned}\tag{2}\]
In words, \(\Phi\) divides \(X\) by its Frobenius norm
\(\lVert X\rVert_F\), so that every singular value lies in \([0,1]\),
and then applies the odd polynomial \(p\) five times to each singular
value (\(f=p\circ p\circ p\circ p\circ p\)) while keeping the singular
vectors. These five Newton--Schulz iterations push small and large
singular values toward 1, so \(\Phi(X)\) is close to the orthogonal
factor \(UV^\top\). In practice the iterations are matrix products and
no SVD is computed. We write NS5 for this map and NS0 for normalization
alone (\(f(z)=z\)). Embeddings, the output layer and normalization gains
use AdamW. Table A1 in Appendix A collects the notation.

\textbf{Data switches.} Our schedule uses source A (web text) for the
first 50\% of steps, source B (Python code) for the next 25\%, and A
again for the last 25\%. We call the two steps where the source changes
\(b_1\) (A is removed) and \(b_2\) (B is removed).

\textbf{How we measure forgetting.} Let \(L_A(t)\) and \(L_B(t)\) be the
held-out losses on the two sources after update \(t\). We use three
quantities.

\begin{itemize}
\tightlist
\item
  \emph{Short-term rise.} The loss on the removed source 50 updates
  after the switch, relative to the switch:
  \[\begin{aligned}\mathrm{I50}&=L_A(b_1+50)-L_A(b_1),\\ \mathrm{excess}&=\mathrm{I50}^{\rm Muon}-\mathrm{I50}^{\rm AdamW}.\end{aligned}\tag{3}\]
  J50 is defined in the same way for source B at \(b_2\).
\item
  \emph{Rise at equal progress.} Muon learns the new source faster, so a
  larger rise after 50 updates could simply mean that Muon has moved
  further. We therefore also fix a target value of the code loss, say
  \(L_B=1.7\), find the first update at which each optimizer reaches it,
  and compare how much \(L_A\) has risen by then.
\item
  \emph{Endpoint after an anneal.} Staged recipes often end with a short
  annealing stage. From the checkpoint at \(b_1\) we train 300 updates
  on code while the learning rate decays linearly to 0.1 times its
  value, and report both losses at the end, \(T=b_1+300\).
\end{itemize}

\textbf{Branches and pre-registration.} We save the weights and
optimizer states at \(b_1\). An intervention, such as clearing the
momentum, is a \emph{branch}: it restarts from this saved state, applies
the intervention, and sees exactly the same batches as the unmodified
\emph{retained} branch (an unmodified restart reproduces its parent's
I50 within 0.001). The effect of an intervention is the difference
between the two branches at the endpoint:
\[\begin{aligned}\mathrm{benefit}&=L_A^{\rm retain}(T)-L_A^{\rm interv}(T),\\ \mathrm{code\ cost}&=L_B^{\rm interv}(T)-L_B^{\rm retain}(T).\end{aligned}\tag{4}\]
A positive benefit means less forgetting, and a negative code cost means
the new source was learned slightly better. To check that a benefit is
caused by the switch and not by the intervention in general, we also
apply it to a branch that keeps training on A, and call the difference
between the two benefits the \emph{interaction}. The width-512
experiments use three seeds (1337, 2027, 4242). At width 2048 seed 1337
was used for discovery, and the validation criteria were frozen before
seeds 2027 and 4242 reached the switch; a dagger (\textdagger{}) marks a value from
the discovery seed only.

\section{Method: clearing stale momentum, and why attenuation is
weak}\label{method-clearing-stale-momentum-and-why-attenuation-is-weak}

\subsection{Stale and live momentum}\label{stale-and-live-momentum}

Let \(M_0\) be the momentum buffer at the switch. Each later update
multiplies whatever is already in the buffer by $\beta$, so the old buffer
never disappears; it only decays. Unrolling Eq. (1), the Newton--Schulz
input at update \(t\) after the switch (\(t=0\) is the first update
after it) is
\[X_{\rm keep}=X_{\rm live}+H_t,\qquad H_t=\beta^{t+2}M_0.\tag{5}\]
\(X_{\rm keep}\) is the input Muon actually uses when the buffer is
retained. \(X_{\rm live}\) is the part of that input built from the
post-switch gradients of the same run. It is not the input of a
separately trained branch whose buffer was cleared: such a branch sees
different weights, and hence different gradients, from its second update
on. \(H_t\) is what remains of the pre-switch buffer; its exponent is
\(t+2\) because both the buffer update and the Nesterov combination in
Eq. (1) multiply the old buffer by $\beta$. We call \(H_t\) the \emph{stale}
part and \(X_{\rm live}\) the \emph{live} part. All decompositions in
this paper are taken along one tracked trajectory in this sense.
Tracking the two separately along a training run reproduces plain Muon
within 0.001 in endpoint web loss.

\subsection{Clearing, and the baselines it is compared
with}\label{clearing-and-the-baselines-it-is-compared-with}

\textbf{Algorithm 1 (clear stale momentum).} At a known data switch, set
the momentum buffers of all Muon-updated matrices to zero. Keep
everything else: the AdamW states and step counts, and the learning-rate
schedule. The operation costs nothing and needs no old data. On the
cleared branch the stale part of Eq. (5) is zero at every later update.
For AdamW the analogous operation zeroes the first moment of all
parameters.

We compare clearing with five alternatives:

\begin{itemize}
\tightlist
\item
  \emph{Full optimizer reset}: also zero AdamW's first and second
  moments and its step counts, as if training restarted.
\item
  \emph{Learning-rate rewarm}: keep all state, but restart the learning
  rate from zero and raise it linearly over 30 updates.
\item
  \emph{Replay}: keep all state, and include a few sequences of the old
  source in every batch after the switch.
\item
  \emph{Delayed zeroing}: clear the buffer 10 or 30 updates after the
  switch instead of at it, as when the switch is noticed late.
\item
  \emph{Retroactive subtraction}: at the same late point, remove only
  the remaining pre-switch part \(H_t\) and keep the momentum built from
  new gradients.
\end{itemize}

\subsection{Input and output doses}\label{input-and-output-doses}

Clearing removes the stale part completely. A gentler option is to keep
a fraction of it, and there are two places to do this. Let
\[D_t(a)=\Phi(X_{{\rm live},t}+aH_t)-\Phi(X_{{\rm live},t})\tag{6}\] be
the change in the update at step \(t\) caused by a fraction
\(a\in[0,1]\) of the stale part; \(D_t(1)\) is the full stale effect.
Dropping the index \(t\),
\[\begin{aligned}\text{input dose } a:&\quad \Phi(X_{\rm live}+aH)=\Phi(X_{\rm live})+D(a),\\ \text{output dose } \lambda:&\quad \Phi(X_{\rm live})+\lambda D(1).\end{aligned}\tag{7}\]
An input (state) dose multiplies the stored buffer by \(a\) once, at the
switch, and lets Muon map the result. An output (update) dose leaves the
buffer intact but scales the stale effect on every update by $\lambda$. If
\(\Phi\) were linear the two would be the same for \(a=\lambda\). For
Muon they need not be, and Section 5.4 shows that they are not.

\subsection{Why finite Newton--Schulz makes the two
differ}\label{why-finite-newtonschulz-makes-the-two-differ}

\textbf{Proposition (orthogonal blocks).} Write the live input as
\(N=X_{\rm live}=U_N\Sigma_NV_N^\top\) and the stale part as
\(H=U_H\Sigma_HV_H^\top\). \emph{If their row spaces and their column
spaces are mutually orthogonal}, the singular values of \(N+aH\) are
those of \(N\) together with \(a\) times those of \(H\), and its
Frobenius norm, which is the normalizer in Eq. (2), is
\(\rho(a)=(\lVert N\rVert_F^2+a^2\lVert H\rVert_F^2)^{1/2}\). Then
\[\begin{aligned}D(a)={}&U_N\big[f(\Sigma_N/\rho(a))-f(\Sigma_N/\rho(0))\big]V_N^\top\\&+U_H f(a\Sigma_H/\rho(a))V_H^\top .\end{aligned}\tag{8}\]

The two terms have a simple meaning. The second is the output along the
stale directions. The first is a side effect on the live directions:
adding \(aH\) enlarges the normalizer \(\rho(a)\), which lowers the
normalized live singular values, and because \(f\) is not monotone the
live outputs can move either way. This term exists with normalization
alone.

Now consider how \(D(a)\) depends on \(a\). When \(a\Sigma_H/\rho\) is
small, five iterations act almost linearly, \(f(z)\approx3.4445^5z\),
and if the stale part is also too small to change the normalizer
(\(a\lVert H\rVert_F\ll\lVert N\rVert_F\)), \(D(a)\) is proportional to
\(a\). When \(a\Sigma_H/\rho\) is large, \(f\) saturates near 1, and the
second term hardly depends on \(a\). If the first term is also small or
changes little, halving the stored history barely changes the update.
The saturated range is wide: five iterations map every normalized
singular value in \([0.01, 1]\) into \([0.68, 1.13]\), whereas the
linear approximation holds only below about \(10^{-3}\) (Appendix B).
Right after a switch the stale directions are strong and saturated; as
\(\beta^t\) decays they enter the linear range.

Orthogonality is an idealization; we observe only that the stale
momentum has little energy in the dominant subspace of the new
gradients. The proposition therefore explains the two regimes, and
Section 5.4 measures the actual map on the actual inputs without
assuming orthogonality (Appendix B.1 gives an exact finite-difference
identity for that case).

\section{Experiments}\label{experiments}

\begin{figure}[htbp]
\centering
\includegraphics[width=\linewidth]{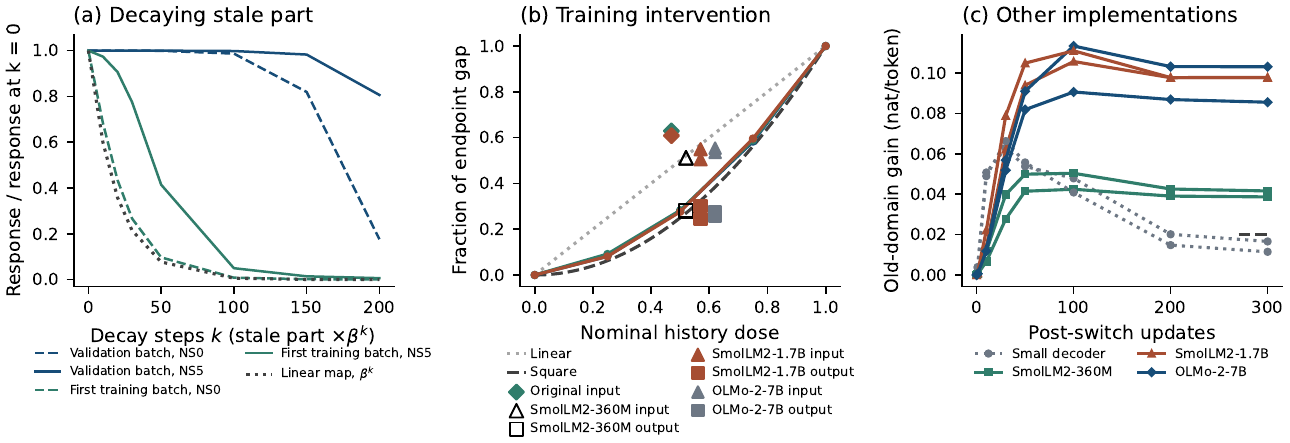}
\caption{How Muon responds to stale momentum. (a) Fixed inputs. We take the live input $N$ and the stale part $H$ at the switch, shrink the stale part to $\beta^kH$ as $k$ later updates would, and plot the size of the change it makes to the update, $\lVert\Phi(N+\beta^kH)-\Phi(N)\rVert_F$, divided by its value at $k=0$. Solid lines use Newton--Schulz (NS5), dashed lines normalization alone (NS0), and the dotted line $\beta^k$ is what a linear map would give. Medians over six held-out Python batches (validation batch) and over the first training batch of three seeds. On the training batches NS5 keeps most of the response for about 20 updates while NS0 decays almost like $\beta^k$; on the extremely clipped validation batches both maps saturate (Table B2). (b) Fraction of the endpoint web-loss gap left at each nominal dose. Circles: output doses at width 2048 (three seeds); diamonds: input half-doses at width 2048; triangles and squares: input and output half-doses on SmolLM2-360M (open), SmolLM2-1.7B (red) and OLMo-2-7B (grey). All half-doses are at nominal dose 0.5 and are spread horizontally so that they do not overlap. Every marker or line is one seed or stream, so the spread is visible directly. Dotted: linear law; dashed: square law. (c) Web-loss benefit of clearing during the anneal after switching to Python, in a small independent decoder, SmolLM2-360M, SmolLM2-1.7B and OLMo-2-7B (two streams each). The dashed segment marks the registered endpoint criterion of 0.02.}
\label{fig:evidence}
\end{figure}

\textbf{Setup.} Source A is web text from
\href{https://huggingface.co/datasets/kjj0/finewebedu10B-gpt2}{FineWeb-Edu
GPT-2 shards} (Penedo et al., 2024) and source B is Python code from
\href{https://huggingface.co/datasets/codeparrot/codeparrot-clean}{CodeParrot
Clean}, both with the GPT-2 tokenizer; both optimizers see the same
batches in the same order. The models are decoder-only Transformers with
8 layers, RMSNorm, rotary embeddings, SwiGLU MLPs and 1,024-token
context, at widths 256 to 2048 (6M to 405M non-embedding parameters).
Both optimizers use one $\mu$P learning rate (Yang et al., 2022) with 4\%
warmup and then a constant rate, so that switches are not confounded
with decay. Runs at width 2048 train on 3.0B tokens. Appendix C.7 gives
the full configuration. The decision rule of every pre-registered test,
and its outcome, is listed in Appendix A; in the text we point out the
failed ones.

\subsection{Muon forgets more after a source is
removed}\label{muon-forgets-more-after-a-source-is-removed}

\textbf{Main configuration.} At width 2048 we fix code-loss targets of
1.8, 1.7 and 1.6 and measure how much the web loss has risen when each
optimizer first reaches them. Muon's rise exceeds AdamW's at every
target in all three seeds, by 0.11--0.23 (Table 1). Muon reaches each
target a little earlier, so it does learn faster, but that cannot
explain the gap, because the comparison is at the same code loss.

The anneal makes the cost concrete. Before the switch Muon's web loss
was lower than AdamW's; after the 300-update anneal on code it is
higher, by 0.08--0.15, even though its code loss is lower (Figure 1a).

\emph{Table 1. Width 2048, the two validation seeds, whose criteria were
fixed before they reached the switch. The three code-loss targets are
repeated measurements along one pair of trajectories, not independent
samples.}

{\def\LTcaptype{none} 
\begin{longtable}[]{@{}
  >{\raggedright\arraybackslash}p{(\linewidth - 8\tabcolsep) * \real{0.1667}}
  >{\raggedright\arraybackslash}p{(\linewidth - 8\tabcolsep) * \real{0.1667}}
  >{\raggedleft\arraybackslash}p{(\linewidth - 8\tabcolsep) * \real{0.2222}}
  >{\raggedleft\arraybackslash}p{(\linewidth - 8\tabcolsep) * \real{0.2222}}
  >{\raggedleft\arraybackslash}p{(\linewidth - 8\tabcolsep) * \real{0.2222}}@{}}
\toprule\noalign{}
\begin{minipage}[b]{\linewidth}\raggedright
Validation seed
\end{minipage} & \begin{minipage}[b]{\linewidth}\raggedright
Muon's excess web-loss rise at code loss 1.8 / 1.7 / 1.6
\end{minipage} & \begin{minipage}[b]{\linewidth}\raggedleft
Endpoint web loss, Muon $-$ AdamW
\end{minipage} & \begin{minipage}[b]{\linewidth}\raggedleft
Web loss saved by clearing (Muon)
\end{minipage} & \begin{minipage}[b]{\linewidth}\raggedleft
Code-loss change from clearing (Muon)
\end{minipage} \\
\midrule\noalign{}
\endhead
\bottomrule\noalign{}
\endlastfoot
2027 & 0.1147 / 0.1534 / 0.1686 & +0.1250 & 0.1268 & $-$0.0040 \\
4242 & 0.1290 / 0.1710 / 0.1754 & +0.0839 & 0.1250 & $-$0.0022 \\
\end{longtable}
}

\textbf{Where the excess holds.} Fifty updates after the switch, Muon's
web loss has risen more than AdamW's at every width. At equal code loss,
however, the excess appears only in our main, wide and shallow
configuration: at width 512 it is a matter of timing, and a 24-layer,
width-1024 model shows none (Appendix C.5). The learning rate was tuned
at the base width and not re-tuned at width 2048. The excess also needs
the source to be removed completely; keeping a quarter of the batch from
the old source removes almost all of it (Appendix C.1).

\subsection{Clearing removes much of the
excess}\label{clearing-removes-much-of-the-excess}

\textbf{Main result.} At width 2048, clearing Muon's matrix momentum at
the switch lowers the endpoint web loss by about 0.13 nats per token in
all three seeds, and code loss slightly as well (Table 1). When training
instead continues on web text, clearing changes the endpoint by only
about 0.001, so the benefit is specific to the switch. This
switch-specific benefit is larger for Muon than for AdamW, and the
pre-registered criteria for it held in both validation seeds. Table 2
summarizes the result across models.

\emph{Table 2. Clearing at the switch across models. Benefit and code
cost are defined in Eq. (4); the last two columns give the fraction of
the damage left by input and output half-doses (Eq. 7). Ranges are over
seeds or streams. OLMo-2-7B uses one quarter of the registered learning
rates (Section 5.3).}

{\def\LTcaptype{none} 
\begin{longtable}[]{@{}
  >{\raggedright\arraybackslash}p{(\linewidth - 12\tabcolsep) * \real{0.1429}}
  >{\raggedright\arraybackslash}p{(\linewidth - 12\tabcolsep) * \real{0.1429}}
  >{\raggedright\arraybackslash}p{(\linewidth - 12\tabcolsep) * \real{0.1429}}
  >{\raggedright\arraybackslash}p{(\linewidth - 12\tabcolsep) * \real{0.1429}}
  >{\raggedright\arraybackslash}p{(\linewidth - 12\tabcolsep) * \real{0.1429}}
  >{\raggedright\arraybackslash}p{(\linewidth - 12\tabcolsep) * \real{0.1429}}
  >{\raggedright\arraybackslash}p{(\linewidth - 12\tabcolsep) * \real{0.1429}}@{}}
\toprule\noalign{}
\begin{minipage}[b]{\linewidth}\raggedright
Model
\end{minipage} & \begin{minipage}[b]{\linewidth}\raggedright
Seeds or streams
\end{minipage} & \begin{minipage}[b]{\linewidth}\raggedright
Benefit after switch
\end{minipage} & \begin{minipage}[b]{\linewidth}\raggedright
Benefit when continuing
\end{minipage} & \begin{minipage}[b]{\linewidth}\raggedright
Code cost
\end{minipage} & \begin{minipage}[b]{\linewidth}\raggedright
Input half-dose leaves
\end{minipage} & \begin{minipage}[b]{\linewidth}\raggedright
Output half-dose leaves
\end{minipage} \\
\midrule\noalign{}
\endhead
\bottomrule\noalign{}
\endlastfoot
Width 2048 (ours, 405M) & 3 & 0.125--0.130 & 0.0012--0.0013 & $-$0.004 to
$-$0.002 & 0.61--0.63 & 0.27--0.28 \\
SmolLM2-360M, native Muon & 4 & 0.036--0.052 & $\leq$ 0.001 & $\leq$ 0 & 0.51 &
0.28 \\
SmolLM2-1.7B, native Muon & 2 & 0.098 & 0.003 & $\leq$ 0 & 0.51--0.55 &
0.25--0.30 \\
OLMo-2-7B, native Muon & 2 & 0.086--0.103 & 0.003--0.004 & $-$0.001 to
+0.001 & 0.54--0.55 & 0.26--0.28 \\
Small independent decoder, native Muon & 2 & 0.011--0.017 & $-$0.0002 to
0.0011 & $-$0.0035 to +0.0001 & -- & -- \\
\end{longtable}
}

\textbf{Baselines.} Resetting the whole optimizer is worse than doing
nothing: AdamW's freshly zeroed second moment makes its first update
about four times larger than usual, and both losses rise. A 30-update
learning-rate rewarm helps, but less than clearing, and it costs code
loss. Replaying a few old sequences per batch helps much more than
clearing, and clearing still adds to it (Appendix C.3).

\textbf{How much of the optimizer gap is stale momentum.} Clearing also
helps AdamW, so the fair comparison clears both. Muon then still forgets
more than AdamW, but the excess shrinks by more than half: stale
momentum accounts for 55--62\% of it. Section 5.6 returns to the rest.

\textbf{Rare-token gradient spikes are not the cause.} Python tokens
never seen in web text have near-zero input embeddings, and in two seeds
they produce one extreme gradient shortly after the switch. Rescaling
only those embedding rows removes the spike and keeps 98.5--99.8\% of
the clearing benefit (Appendix C.3). The same spikes explain why our
fixed-input test on held-out Python batches failed: those batches are
dominated by clipped extreme gradients, under which even normalization
alone saturates. After the same repair, a registered re-run of that test
passes on all six batches (Table B2).

\subsection{External validation on public
checkpoints}\label{external-validation-on-public-checkpoints}

\textbf{Setup.} We start four independent data streams from the public
SmolLM2-360M base model (Allal et al., 2025), trained with Transformers
and native PyTorch Muon. Each stream first trains 500 updates on its own
ClimbMix shard, so that the momentum summarizes web-like data, and is
then branched four ways: continue on ClimbMix or switch to Python, with
the Muon momentum retained or cleared. Every branch runs a 300-update
cosine anneal. The model, tokenizer, Muon implementation and the origin
of the momentum all differ from the main setting (Appendix C.6).

\textbf{Clearing helps in every stream.} Clearing improves ClimbMix loss
after the switch in all four streams (Table 2; Figure 2c); a bootstrap
over evaluation sequences puts every stream's switch-specific benefit
above 0.03. The benefit survives a 1,000-update anneal, and no zero-shot
accuracy difference on HellaSwag, ARC-Easy, PIQA or LAMBADA is reliably
negative (Appendix C.6).

\textbf{Against standard remedies.} Under a protocol fixed before these
arms, clearing beat a full optimizer reset and a 30-update rewarm in
every stream. Two other predictions failed: on top of heavy replay
clearing adds very little, and subtracting only the pre-switch part of
the buffer 30 updates late recovers less than plain zeroing. We
therefore recommend plain zeroing, which still recovers the full benefit
ten updates late.

\textbf{Scale: 1.7B and 7B.} We repeated the pipeline at two larger
sizes, each registered before its weights were downloaded. On
SmolLM2-1.7B, with unchanged data, learning rates and criteria, clearing
improves ClimbMix loss by 0.098, about half of the switch-induced rise.
On OLMo-2-7B (OLMo et al., 2024) the only implementation change is that
the optimizer states live in CPU memory, which is bit-identical to
native Muon in a deterministic check. With the original learning rates,
however, the 500-update warm-up on ClimbMix itself damaged the model, so
we scaled both learning rates by 1/4, chosen by a rule fixed in advance
that uses only pre-switch data (Appendix C.6). Clearing then improves
ClimbMix loss by 0.09--0.10, and the input half-dose again leaves about
twice as much damage as the output half-dose (Table 2). Zero-shot
accuracy on four benchmarks does not fall after clearing at 360M or at
7B (Table C12). Checkpoints that differ in more than size do not
establish a scaling trend, but the effect and its dose asymmetry persist
up to 7B.

\subsection{Mechanism tests}\label{mechanism-tests}

Table 3 collects the main mechanism measurements; the paragraphs below
explain them.

\emph{Table 3. Mechanism measurements (width 2048 unless stated; ranges
over three seeds). Appendix B.3 gives every seed.}

{\def\LTcaptype{none} 
\begin{longtable}[]{@{}
  >{\raggedright\arraybackslash}p{(\linewidth - 2\tabcolsep) * \real{0.5000}}
  >{\raggedright\arraybackslash}p{(\linewidth - 2\tabcolsep) * \real{0.5000}}@{}}
\toprule\noalign{}
\begin{minipage}[b]{\linewidth}\raggedright
Measurement
\end{minipage} & \begin{minipage}[b]{\linewidth}\raggedright
Value
\end{minipage} \\
\midrule\noalign{}
\endhead
\bottomrule\noalign{}
\endlastfoot
Stale share of the update input, 10 updates after the switch &
0.31--0.38 \\
Relative change of the update caused by the stale part: NS0 / NS5 /
exact polar factor & 0.33--0.40 / 0.94--1.00 / 1.09--1.16 \\
Damage left by halving the stored momentum (input dose) / its update
contribution (output dose) & 0.61--0.63 / 0.27--0.28 \\
Half the stale input, response norm relative to the full stale response:
NS5 / NS0 (first batch) & 0.95--0.96 / 0.58--0.60 \\
Share of the input--output half-dose gap carried by the response length
(width 512) & 65--68\% \\
Clearing benefit recovered when only the stale response's length decays
as under NS0 & 60--61\% \\
Input minus output half-dose gap (width 512): NS5 / Polar Express / NS3
& 0.28--0.31 / 0.28--0.30 / 0.14--0.17 \\
\end{longtable}
}

\textbf{The stale effect outlasts the stale input.} Ten updates after
the switch, the stale part is only about a third of the update input,
yet removing it would change the update by about the update's full norm.
Comparing a norm share with an orthogonalized output is not like for
like, so before running we registered the same measurement on the same
inputs under two reference maps (Table B4). Normalization alone (NS0),
which allocates the output in proportion to norm, tracks the input
share. The exact polar factor \(UV^\top\), which allocates it by
direction, gives an even larger change. Five Newton--Schulz iterations
lie in between, much closer to the polar factor. The persistence is
therefore what orthogonalization implies, not an artifact of the
measurement; the rest of this section asks what it costs.

\textbf{Where the dose is applied matters.} For AdamW, scaling the stale
buffer by $\alpha$ at the switch gives damage roughly quadratic in $\alpha$. For Muon,
a quarter of the stale momentum already leaves a third of the damage.
Scaling the stale contribution to every update instead (an output dose)
follows the square law (Figure 2b). At the same nominal half dose, the
input dose leaves more than twice as much damage as the output dose, and
the same gap appears in all three public checkpoints (Table 2).

\textbf{Saturation on the real inputs.} On the actual first training
batch, half the stale input still produces almost the full stale
response with five Newton--Schulz iterations, against about 60\% with
normalization alone (Table B3). The effect grows with the number of
iterations: twenty updates after the switch, a fixed training batch
keeps 0.44 of its response with NS0 and 0.93 with seven iterations
(Table B2). To see whether this length difference matters for the loss,
three registered arms sit between the input and output half-doses at
width 512 and swap, in turn, the response direction, its length ratio
and the remaining scale. The length ratio carries about two thirds of
the gap, the direction about one third (Table C18). The gap is not tied
to our NS5 coefficients: switching the map after the switch to the Polar
Express polynomial (Amsel et al., 2025) leaves it unchanged, while three
iterations, which saturate less, halve it (Table 3; Table B6).

\textbf{How much of the clearing benefit is saturation.} At full dose we
registered a counterfactual: keep the native live update and the
direction of the native stale response, but let that response's length
decay as it would under normalization alone (NS0-decay), rather than at
the slower saturated rate. This recovers about 60\% of the benefit of
clearing at width 2048, with both a 300- and a 1,000-update anneal
(Figure 3b; Table C19). Other reference decays recover between 49\% and
83\%, so this is an estimate under one counterfactual, not a unique
mediation share. It is also a fraction of the benefit of clearing, not
of Muon's excess over AdamW, and the two percentages should not be
multiplied.

\textbf{Saturation along the training trajectory.} Figure 3a follows the
half-dose ratio \(q_t=\lVert D_t(1/2)\rVert_F/\lVert D_t(1)\rVert_F\)
along the retained runs: it starts near 0.9 and falls to about 0.53 by
update 50, while the NS0 ratio stays near the linear value 0.5. A damage
formula built on this ratio and fixed before evaluation predicts the
damage left by input doses within 0.065 in three settings, but it does
not beat a fitted power law at two new doses; Appendix B.3 gives the
formula and all tests.

\begin{figure}[htbp]
\centering
\includegraphics[width=\linewidth]{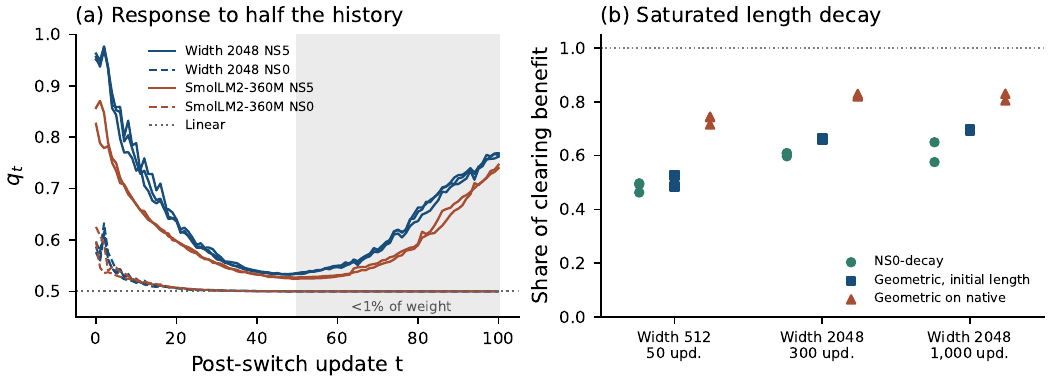}
\caption{Why attenuating the stored momentum is weak. (a) Ratio $q_t=\lVert D_t(1/2)\rVert/\lVert D_t(1)\rVert$ along each retained-state trajectory (three width-2048 seeds, two SmolLM2 streams). A linear map gives 0.5; finite Newton--Schulz (NS5) saturates early, normalization alone (NS0) does not. Shaded: less than 1\% of the weighted change remains. (b) Fraction of the clearing benefit recovered when only the length of the stale response decays differently, with the native direction and live update kept (one point per seed; Table C19). Dotted: clearing.}
\label{fig:qtrack}
\end{figure}

\textbf{Early damage is reversible.} Clearing Muon's momentum 10 updates
after the switch keeps almost all of the benefit, and 30 updates late
about two thirds. Clearing only the attention or only the MLP matrices
each removes about 60\% of the full benefit, so the damage is not
confined to one layer type (Table B2).

\subsection{Lowering momentum at the
switch}\label{lowering-momentum-at-the-switch}

Clearing removes the stale buffer once and leaves $\beta$ where it was.
We also asked whether lowering $\beta$ from the switch on can take its
place. Except for the public checkpoint at the end, all runs in this
section are at width 512 and branch from the saved states at $b_1$ of
seeds 1337, 2027 and 4242; from that point
$\beta$ is 0.95, 0.90 or 0.80, with the buffer retained or cleared. We
had seen seed 1337 at a constant rate before fixing the decision rules,
so seeds 2027 and 4242 are its confirmatory test (Appendix A; every seed
in Table C21). Two further seeds, registered later for the $\beta=0.95$
and 0.8 arms, are reported in Table C24.

\emph{Table 4. Lowering $\beta$ at the switch, width 512, means over
three seeds. Web is the removed source and code the new one. The
``100 updates'' arms change $\beta$ or Muon's learning rate for the first
100 updates only. LR $\times$ scales Muon's learning rate.}

{\def\LTcaptype{none} 
\begin{longtable}[]{@{}lcccc@{}}
\toprule\noalign{}
 & \multicolumn{2}{c}{Constant rate} & \multicolumn{2}{c}{300-update anneal} \\
Arm & I50 & code, 110--300 & end web & end code \\
\midrule\noalign{}
\endhead
\bottomrule\noalign{}
\endlastfoot
0.95, retained & 0.696 & 1.676 & 4.703 & 1.543 \\
0.95, cleared & 0.401 & 1.671 & 4.595 & 1.539 \\
0.90, retained & 0.423 & 1.650 & -- & -- \\
0.90, cleared & 0.323 & 1.649 & -- & -- \\
0.80, retained & 0.291 & 1.643 & 4.442 & 1.563 \\
0.80, cleared & 0.261 & 1.642 & 4.428 & 1.562 \\
0.80 for 100 updates, retained & -- & -- & 4.520 & 1.546 \\
0.95, LR $\times 0.7$, retained & -- & -- & 4.579 & 1.563 \\
0.95, LR $\times 0.5$, retained & -- & -- & 4.495 & 1.589 \\
0.95, LR $\times 0.7$ for 100 updates, retained & -- & -- & 4.608 & 1.549 \\
0.95, LR $\times 0.5$ for 100 updates, retained & -- & -- & 4.552 & 1.556 \\
\end{longtable}
}

\textbf{Constant learning rate.} With the buffer retained, $\beta=0.8$
raises web loss by 0.29 over the first 50 updates, against 0.40 for
clearing at $\beta=0.95$. Web loss stays lower over updates 110--300 and
code loss is no higher. The registered criterion for replacing clearing
passed in all three seeds, at 0.8 and at 0.9. Lower $\beta$ helps twice:
the retained buffer does less damage (retaining costs 0.30 more than
clearing at 0.95 and 0.03 more at 0.8), and forgetting with a cleared
buffer also falls, from 0.40 to 0.26.

\textbf{At width 512 a whole anneal has a price.} At the endpoint,
$\beta=0.8$ with the buffer retained ends with web loss 0.14--0.17 below
clearing and code loss 0.023--0.025 above it, so the registered
requirement of at most 0.01 failed in all three seeds. In a post hoc
comparison at equal progress, clearing at 0.95 first reaches the same
code loss at update 270, where its web loss is still 0.16--0.18 above the
$\beta=0.8$ endpoint. Using 0.8 for the first 100 updates only keeps part
of the gain at little cost: web loss ends 0.07--0.09 below clearing and
code loss 0.006--0.008 above it, which passes the same requirement in all
three seeds.

\textbf{The cost comes with a low learning rate.} Under the 300-update
anneal, code loss with $\beta=0.8$ retained stays above that with 0.95
cleared from update 170--180 onward, or 1,748--1,848 under the 3,000-update
anneal (post hoc). Both onsets occur at 0.45--0.49 of the base rate.
At the constant base rate the gap starts positive but is negative at every
evaluation from update 50 to 300 in all five seeds. To separate rate from progress, we
registered a test with all parameter groups held at a constant 0.45 or 0.13
of the base rate. The code-loss gap, $\beta=0.8$ retained minus 0.95
cleared, averaged over updates 200--300, is $-0.033$ at the base rate,
$+0.023$ at 0.45 and $+0.053$ at 0.13, with the same sign in every seed
(Table C26). A low constant rate sufficed to reproduce the cost in this
setting, meeting the registered criterion. The web-loss saving fell from
0.35 to 0.13 and 0.04.

We then registered restoring $\beta=0.95$ after 180 updates, 60\% of the
anneal, requiring a code loss within 0.01 of clearing and a web loss at
least 0.02 below that of restoring after 100. It ended 0.12--0.14 below
clearing in web loss, beating the earlier restore, but 0.019--0.020 above
it in code loss, so it failed (Table C27). Restoring later keeps more of
the old source and gives up more of the new one.

\textbf{It is not a smaller step.} The orthogonalized update fixes
Muon's step length, so $\beta$ leaves it unchanged (0.878 per update at
both values). Scaling Muon's learning rate at $\beta=0.95$ instead does
not reproduce the gain: at $\times 0.7$ the code loss matches $\beta=0.8$
but web loss is 0.13--0.14 higher, and at $\times 0.5$ both losses are
higher. The same holds for the first 100 updates alone: compared with
using $\beta=0.8$ for them, a rate of $\times 0.5$ ends with web loss
0.03--0.04 and code loss 0.01 higher, and $\times 0.7$ with web loss
about 0.09 higher, in every seed.

\textbf{What matters is the change in $\beta$.} A lower $\beta$ held for
the whole run did not reduce forgetting: in our earlier sweep I50 with the
buffer retained was 0.66, 0.68 and 0.71 at $\beta=0.9$, 0.95 and 0.98. We
therefore pre-trained at 0.9 and changed $\beta$ only at the switch
(the sweep is the one behind the momentum row of Table C6).
With the buffer retained, keeping 0.9 gives I50 0.67, lowering to 0.8
gives 0.39 and raising to 0.95 gives 1.15 (means of three seeds). The
registered order in web loss over updates 110--300, lowering below
keeping below raising, holds in every seed. The gain belongs to lowering
$\beta$ below the value the run was trained with, not to a low $\beta$ as
such.

\textbf{Why not train at $\beta=0.8$ from the start?} We registered this
check before pre-training three seeds at 0.8. Their Muon matrices reach the
switch with joint Frobenius norm 100.7--100.9, against 208.1--208.7
after 0.95 and 142.7--143.0 after 0.9, consistent with fixed-length updates
that are less aligned at lower $\beta$. Keeping 0.8 after the switch with a
cleared buffer, web loss rose by 1.33--1.37 over 300 updates,
within 0.05 of training at 0.95 throughout in every seed (1.32--1.35),
and 0.34--0.40 more than when $\beta$ is lowered only at the switch,
with new-source loss 0.005--0.016 higher. We had also predicted that
net displacement divided by the initial norm would match the value for
0.95 throughout within 0.02. It was 0.35 versus 0.38, so the registered test
failed as a whole (Table C28). Post hoc, at its own $\beta$ each of the
three settings moves a similar fraction of its norm (0.35--0.38) and forgets
a similar amount; lowering $\beta$ at the switch keeps the large norm of
0.95 and halves the fraction (0.195).
Across eight conditions with the same AdamW rate, the rise was nearly
linear in this ratio at update 300 but not earlier. Of 12 runs with all
rates reduced, only one fell in the registered range $[0.195,0.527]$
(seed 2027, 0.45 of base, 0.95 cleared). Its rise was 0.613 versus 0.978
predicted, outside the 0.05 tolerance. The other two seeds of that arm lie
less than 0.001 below the range and miss by 0.35 as well. Huang et al.~(2026) discuss growth
in Muon's weight norms at fixed update length.

\textbf{What changes in the trajectory.} Over 300 updates after the
switch with a cleared buffer, both settings travel the same path length,
but at $\beta=0.8$ successive updates are less aligned (mean cosine 0.48
against 0.78), each update is better aligned with the current gradient
(0.17 against 0.12), and the weights end half as far from where they
started. Higher momentum correlating successive Muon updates is what
theory predicts even for independent gradients (Graldi et al., 2026,
Appendix E.6.3). The registered predictions, a shorter distance and less
aligned updates with code loss no higher, held in every seed. Without a
switch, $\beta=0.8$ also halves the distance, yet lowers web loss over
updates 110--300 by only 0.06, against 0.40--0.42 after the switch. These
are descriptions of the runs, not a demonstration of cause.

\textbf{Is it the shorter distance?} We then registered one
intervention. It keeps $\beta=0.95$ and, after each update, pulls the
Muon matrices back toward their weights at the switch whenever they are
farther from them than the $\beta=0.8$ run of the same seed was at that
step. The constraint binds at all but at most one update. With a cleared
buffer, web loss
over updates 110--300 falls from 4.94 to 4.63, closing 95--99\% of the gap
to $\beta=0.8$ (4.62), but code loss rises from 1.67 to 1.70, against
1.64 at $\beta=0.8$ (means of three seeds; the retained arms agree, Table
C22). The registered verdict is therefore negative in every seed. Forgetting follows the distance
travelled, but distance alone does not explain the advantage of lower
$\beta$: held to the same distance, $\beta=0.95$ forgets about as little
and learns much less of the new source. Pulling weights back is itself a
crude regularizer toward the old solution, so this does not show which
part of the trajectory matters.

\textbf{Public checkpoint.} We also registered $\beta=0.8$ arms on the
SmolLM2-360M streams 8128 and 9967 (native PyTorch Muon, 300-update
anneal) before running them. The rerun reproduces the clearing benefit of
Table C11 (0.038 and 0.042). Retaining the buffer with $\beta=0.8$ does
better: old-source loss ends at 2.393 in both streams, against 2.415 and
2.412 for clearing at 0.95, and new-source loss is 0.003--0.007
\emph{lower} than after clearing. Its benefit over retaining at 0.95 is
0.061 after the switch and 0.005 when training continues on the old
source. Both registered criteria passed in both streams (Table C23). The
cost on the new source seen at width 512 did not appear here.

\textbf{Where clearing has little left to give.} Clearing gains little
under a long anneal or with old data retained (Section 5.6). Before
running them, we registered arms for both cases: a 3,000-update anneal on
code, and the 300-update anneal with a quarter of every batch still web
text (width 512, three seeds; Table C25). At this width clearing changes
endpoint web loss by less than 0.004 in either. $\beta=0.8$ with the
buffer retained still ends 0.13--0.14 below retaining at 0.95 under the
long anneal, and 0.043 below it with replay, but its code loss is
0.017--0.022 higher than after clearing. The registered criterion for
beating clearing therefore passed in every seed and both settings, and
the one that also required code loss within 0.01 of clearing failed in
every seed and both settings. In a post hoc comparison at equal code
loss, clearing at 0.95 still has web loss 0.16--0.18 higher under the
long anneal and 0.055--0.061 higher with replay, so the gain is not only
slower learning of the new source.

\textbf{Two further seeds.} Seeds 1234 and 3407 give the same verdicts
(Table C24). At the 300-update endpoint, $\beta=0.8$ with the buffer
retained ends 0.14 below clearing in web loss and 0.023 and 0.026 above
it in code loss.

\textbf{Scope.} We tested lower $\beta$ at width 512 and on SmolLM2-360M,
each on one pair of sources. The long anneal and replay were run at width
512 only, with $\beta=0.8$ held from the switch on; restoring $\beta$
after 100 updates was not tried there.

\subsection{Limits and negative
results}\label{limits-and-negative-results}

\textbf{No automatic trigger; gradual drift.} We tried two detectors for
unannounced switches, and both failed their pre-registered tests: a
gradient--momentum cosine detector fired falsely, and a loss-based
detector fired too late in two of four streams. A single needless clear,
by contrast, costs almost nothing. When Python instead rises gradually
over 100 updates, clearing at the start of the ramp helps little, and
clearing at its end helps most (Table C8). We therefore stopped work on
detection. The recommendation is for known boundaries, as in staged
recipes, and under drift to clear once the drift has finished.

\textbf{The benefit shrinks with retained old data and longer anneals.}
Retaining a quarter of the batch from the old source cuts the benefit to
under 0.01, and a 3,000-update anneal to 0.03. With WikiText-103, which
is close to web text, as the new source it is small (Appendix C.4).
Replay is stronger, and clearing is a free addition to it, not a
substitute. At width 512, a lower $\beta$ keeps an advantage under both
the long anneal and replay, at a cost on the new source (Section 5.5).

\textbf{Where the model fails.} With Newton--Schulz replaced by an
elementwise sign, the input half-dose leaves less damage than for Muon
and all three registered predictions failed: the formula describes
Muon's spectral map, not saturating maps in general. A small independent
implementation also falls short of the registered endpoint threshold;
Appendix C.5 lists these and other failed predictions.

\textbf{Few seeds.} Width 2048 rests on three seeds and the public
checkpoints on two to four streams. We report every seed rather than
intervals, because the width-2048 branches did not keep endpoint
weights; only SmolLM2-360M has sequence-level bootstrap intervals (Table
C13).

\textbf{The rest of the optimizer gap.} With both optimizers cleared,
Muon's excess at matched progress changes sign across seeds at width
512. At width 2048 it remains positive, but because Muon starts lower,
its web loss at matched code loss is higher by at most 0.03 (Table C20).
We leave this residual to future work.

\section{Conclusion and outlook}\label{conclusion-and-outlook}

\textbf{What we can recommend.} When a data source is removed from a
pretraining mixture, Muon's stale first moment causes forgetting that
buys no progress on the new source. At a known data switch, zero Muon's
matrix momentum and keep the rest of the optimizer state. In the tested
recipes this removes most of the excess forgetting at no cost, tolerates
a ten-update delay, and holds on public checkpoints from 360M to 7B
parameters. Under gradual drift, zero it once the drift has finished,
and replay old data where available (checklist in Appendix D).

\textbf{A second lever.} Lowering $\beta$ at the switch also reduces
forgetting, including forgetting that clearing does not remove. On
SmolLM2-360M it beat clearing at no cost on the new source. At width 512,
held for a whole anneal it gave up a little on the new source, and held
for the first 100 updates almost nothing. Under a long anneal or with
replay it still forgot less than clearing at width 512, again for about
0.02 on the new source. The cost comes with a low learning rate; when best
to restore $\beta$ is open.

\section*{AI Disclosure Statement}\label{ai-disclosure-statement}
\addcontentsline{toc}{section}{AI Disclosure Statement}

Generative AI tools assisted with literature searches, code development,
and the conduct of experiments. Paired contrasts were checked against
run data and central citations against primary sources. The authors take
responsibility for the manuscript, code, citations, and scientific
conclusions.

\section*{References}\label{references}
\addcontentsline{toc}{section}{References}

\begingroup\small\setlength{\parindent}{0pt}\setlength{\parskip}{3pt}\everypar{\hangindent=1.5em\hangafter=1}

Allal, L. B., Lozhkov, A., Bakouch, E., et al.~SmolLM2: When smol goes
big. \emph{arXiv preprint arXiv:2502.02737}, 2025.

Amsel, N., Persson, D., Musco, C., and Gower, R. M. The Polar Express:
Optimal matrix sign methods and their application to the Muon algorithm.
\emph{arXiv preprint arXiv:2505.16932}, 2025.

Arefin, M. R., et al.~Delayed effects of temporary weight decay in Muon
pretraining. \emph{arXiv preprint arXiv:2611.17876}, 2026.

Benjamin, A. S., Pehle, C., and Daruwalla, K. Continual learning with
the neural tangent ensemble. In \emph{Advances in Neural Information
Processing Systems}, 2024.

CodeParrot. CodeParrot Clean dataset.
\url{https://huggingface.co/datasets/codeparrot/codeparrot-clean}.

Das, A., Verma, V. K., and Mishra, A. Muon-RT: Reusing the teacher's
trajectory for momentum-free Muon for LLM self-distillation.
\emph{arXiv preprint arXiv:2610.41104}, 2026.

Do, T., Dereich, S., and Jentzen, A. On MUON optimization: From
non-convergence to an error analysis with Polar Express and the
Newton--Schulz polynomial from implementations. \emph{arXiv preprint
arXiv:2608.04607}, 2026.

Graldi, J., Orvieto, A., and Koloskova, A. From learning rates to
rotational schedules: Finite-horizon theory on the sphere. \emph{arXiv
preprint arXiv:2611.29579}, 2026.

Hu, Y., et al.~A physical response-and-memory model for Muon
optimization. \emph{arXiv preprint arXiv:2608.22994}, 2026.

Huang, C., Zhang, H., Dai, R., Liu, K., Chu, X., and Koniusz, P.
Angle-Scheduled Muon: Replacing implicit step decay with an explicit
schedule. \emph{arXiv preprint arXiv:2612.34357}, 2026.

Huang, H. How much orthogonalization does Muon need? \emph{arXiv
preprint arXiv:2606.00371}, 2026.

Ibrahim, A., Thérien, B., Gupta, K., et al.~Simple and scalable
strategies to continually pre-train large language models.
\emph{Transactions on Machine Learning Research}, 2024.

Jordan, K., Jin, Y., Boza, V., et al.~Muon: An optimizer for hidden
layers in neural networks.
\url{https://kellerjordan.github.io/posts/muon/}, 2024.

Li, C., et al.~Pretraining data scale reverses the Muon--AdamW
fine-tuning gap. \emph{arXiv preprint arXiv:2611.03633}, 2026.

Li, M. and Tsuchiya, T. Muon with finite Newton--Schulz: The smoothing
benefit in nonsmooth nonconvex optimization. \emph{arXiv preprint
arXiv:2608.26288}, 2026.

Li, P. and Tan, V. Y. F. Last-iterate stationarity of Muon with finitely
many Newton--Schulz iterations. \emph{arXiv preprint arXiv:2610.34158},
2026.

Li, X., et al.~Denoise first, orthogonalize later: Understanding
momentum in Muon via spectral filtering. \emph{arXiv preprint
arXiv:2606.03899}, 2026.

Liu, J., Su, J., Yao, X., et al.~Muon is scalable for LLM training.
\emph{arXiv preprint arXiv:2502.16982}, 2025.

Liu, S., Yin, Y., Shi, Y., Wang, L., and Li, W. When Muon meets task
interference: A spectral perspective on continual learning and model
merging. \emph{arXiv preprint arXiv:2608.27518}, 2026.

Lu, B., et al.~Muon-OGD: Muon-based spectral orthogonal gradient
projection for LLM continual learning. \emph{arXiv preprint
arXiv:2605.08949}, 2026.

Magakyan, G., Parrilo, P., and Ozdaglar, A. Spectral scaling laws of
Muon. \emph{arXiv preprint arXiv:2606.04058}, 2026.

Merity, S., Xiong, C., Bradbury, J., and Socher, R. Pointer sentinel
mixture models. In \emph{International Conference on Learning
Representations}, 2017.

MiniMax. MiniMax-M4: Scaling model intelligence under compute
constraints. \emph{arXiv preprint arXiv:2612.11484}, 2026.

Nguyen, T., et al.~FOGO: Forgetting-aware orthogonalization optimizer.
\emph{arXiv preprint arXiv:2606.10406}, 2026.

OLMo, T., Walsh, P., Soldaini, L., Groeneveld, D., et al.~2 OLMo 2
Furious. \emph{arXiv preprint arXiv:2501.00656}, 2024.

Peng, H., Wang, H., and Yu, Y. Convergence of practical Muon with finite
Newton--Schulz iterations and Nesterov momentum. \emph{arXiv preprint
arXiv:2609.39595}, 2026.

Penedo, G., Kydlíček, H., Ben Allal, L., et al.~The FineWeb datasets:
Decanting the web for the finest text data at scale. In \emph{Advances
in Neural Information Processing Systems Datasets and Benchmarks Track},
2024.

PyTorch. Muon optimizer documentation.
\url{https://docs.pytorch.org/docs/stable/generated/torch.optim.Muon.html}.

Roy, A. and Chakraborty, S. Training-loss guarantees for Muon with
finite-step Newton--Schulz orthogonalization. \emph{arXiv preprint
arXiv:2610.03306}, 2026.

Sincari, S. G., Gheorghe, B. A., and Barbalau, A. Muon can outperform
dedicated continual learning methods. \emph{arXiv preprint
arXiv:2609.24678}, 2026.

Sutskever, I., Martens, J., Dahl, G., and Hinton, G. On the importance of
initialization and momentum in deep learning. In \emph{International
Conference on Machine Learning}, 2013.

Topollai, K. and Choromanska, A. Understanding quantization of optimizer
states in LLM pre-training: Dynamics of state staleness and
effectiveness of state resets. \emph{arXiv preprint arXiv:2603.16731},
2026.

Yang, G., Hu, E. J., Babuschkin, I., et al.~Tensor Programs V: Tuning
large neural networks via zero-shot hyperparameter transfer. \emph{arXiv
preprint arXiv:2203.03466}, 2022.

Zhao, X., et al.~The ephemeral cost of switching optimizers across LLM
training stages. \emph{arXiv preprint arXiv:2610.22650}, 2026.

\par\endgroup

\clearpage
\appendix

\section{Registered decisions}\label{registered-decisions}

{\def\LTcaptype{none} 
\begin{longtable}[]{@{}
  >{\raggedright\arraybackslash}p{(\linewidth - 4\tabcolsep) * \real{0.3333}}
  >{\raggedright\arraybackslash}p{(\linewidth - 4\tabcolsep) * \real{0.3333}}
  >{\raggedright\arraybackslash}p{(\linewidth - 4\tabcolsep) * \real{0.3333}}@{}}
\toprule\noalign{}
\begin{minipage}[b]{\linewidth}\raggedright
Test
\end{minipage} & \begin{minipage}[b]{\linewidth}\raggedright
Registered decision
\end{minipage} & \begin{minipage}[b]{\linewidth}\raggedright
Outcome
\end{minipage} \\
\midrule\noalign{}
\endhead
\bottomrule\noalign{}
\endlastfoot
Main d2048 replication & T1 positive web excess at all shared code loss
levels among 1.8/1.7/1.6 within 200 updates (at least two), mean
\(\geq0.05\). T2 end-of-anneal web gap \(\geq0.05\) with Muon initially
no worse. T3 clearing recovers at least half the T2 gap. & Both
validation seeds passed all three \\
Switch specificity & \(S_\mathrm{Muon}\geq0.05\), cross-optimizer
interaction \(\geq0.03\), \(\lvert R_{\rm stable}\rvert\leq0.02\) for
both optimizers & Both validation seeds passed \\
Fixed-input NS5 dose sweep & At decay step 20, normalized NS5 response
exceeds the fixed linear response by at least 0.15 & Six
checkpoint/batch combinations passed \\
NS5 versus NS0 & At decay step 20, each Python input must show
\(K_5-K_0\geq0.10\) & Zero of six inputs passed \\
NS5 versus NS0 after the embedding repair (registered 12/06 before
running) & The same criterion on the same six inputs, with the batch's
near-zero embedding rows rescaled as in Section 5.2 & Six of six passed
(0.43--0.45; Table B2) \\
Output dose and decay & Monotone dose response near the square
reference. Decay removes at least 50\% of the original endpoint gap at
code cost at most 0.01 & Three seeds passed \\
Matched input versus output half-doses & Input fraction exceeds output
fraction by at least 0.10. Code cost at most 0.010 & Both seeds
passed \\
Calibrated timing intervention & Matched cumulative dose within 10\%.
Late arm web loss higher by at least 0.010 & Dose matched in both seeds.
Endpoint criterion failed in both \\
Short-window forecast & Both classes represented, perfect
classification, fewer errors than the direct 30-update threshold & All
four outcomes low. Forecast did not improve on the constant-low
baseline \\
Embedding-scale robustness & After restoring near-zero rows used on the
incoming stream, preserve at least half the original web gain and at
least 0.050 nat/token, with code cost at most 0.010 & Both seeds
passed \\
Native small-model implementation & End-of-anneal switched-web gain and
interaction at least 0.020, code cost at most 0.010 & Neither seed met
the web-effect thresholds \\
SmolLM2 reset & End-of-anneal switched old-domain gain and interaction
each at least 0.020, code cost at most 0.010 & Both streams passed \\
SmolLM2-1.7B reset (registered before download; same pipeline and
criteria as 360M) & End-of-anneal switched old-domain gain and
interaction each at least 0.020, code cost at most 0.010 & Both streams
passed (0.098; interaction 0.095) \\
SmolLM2-1.7B matched half-doses & Input minus output gap fraction at
least 0.10, each code cost at most 0.010 & Both streams passed (gaps
0.259 and 0.247) \\
OLMo-2-7B offload equivalence (amended to deterministic mode before it
was run) & Offloaded and native Muon agree within \(10^{-6}\) in every
training loss and the final validation loss over 15 updates on
SmolLM2-1.7B & Passed (identical) \\
OLMo-2-7B learning-rate selection (registered after the unstable first
run, before any new run) & First \(s\in\{1/4,1/8\}\) whose 100-update
ClimbMix rise is at most 0.05 & \(s=1/4\) selected (+0.0006) \\
OLMo-2-7B reset (registered before download; same criteria as SmolLM2) &
End-of-anneal switched old-domain gain and interaction each at least
0.020, code cost at most 0.010, each stream & Both streams passed
(0.103, 0.086; interactions 0.099, 0.083). The first run at the original
learning rates is reported in Appendix C.6 and not counted \\
OLMo-2-7B matched half-doses & Input minus output gap fraction at least
0.10, each code cost at most 0.010, each stream & Both streams passed
(gaps 0.279 and 0.279) \\
SmolLM2 delayed removal & Removing residual old momentum after 10
updates recovers at least 60\% of the immediate-reset gain, code cost at
most 0.010 & Both streams passed \\
SmolLM2 matched half-doses & Input minus output gap fraction at least
0.10, each code cost at most 0.010 & Both streams passed \\
SmolLM2 reset under 3/64 replay & Reset gain at least 0.005 with replay,
code cost at most 0.005 & Both streams passed \\
SmolLM2 clearing vs standard baselines (frozen method protocol) & Gain
over full optimizer reset and over 30-update rewarm each at least 0.010,
code cost at most 0.010 & Passed in 4/4 streams \\
SmolLM2 clearing on top of 8/32 replay & Added gain at least 0.005, code
cost at most 0.010 & Failed in 4/4 streams (0.0020--0.0023) \\
SmolLM2 retroactive subtraction vs late zeroing (30 updates) &
Subtraction recovers at least 40\%, has a code advantage of at least
0.002, and loses at most 0.05 recovery to zeroing & Failed in 4/4
streams (no code advantage; zeroing recovers 0.16--0.25 more) \\
Newton--Schulz prediction of the input half-dose (formula and weights
fixed before computing; targets known) & Replay reproduces the retained
endpoint (0.002 SmolLM2, 0.01 width 2048); prediction error at most
0.10; smaller error than NS0 and the linear map & SmolLM2: both streams
passed. Width 2048: both validation seeds passed \\
Cross-optimizer test: sign map in place of Newton--Schulz, width 512,
three seeds & Input half-dose leaves at least 0.5 and more than Muon in
each seed; formula error at most 0.10 at doses 0.25 / 0.5 / 0.75 and
lower mean error than \(a^2\), \(a\) and \(a^{0.792}\) & Failed
(0.40--0.46; formula error up to 0.138; \(P=a\) more accurate) \\
Blind test: same formula at width 512, new doses 0.1 and 0.9
(predictions and baselines recorded before any branch ran) & Error at
most 0.08 at each point; lower mean error than NS0, \(a^2\), \(a\) and a
power law \(a^{0.792}\) fitted to the earlier values & First criterion
held (errors at most 0.065); second failed (0.031 against 0.017 for the
power law) \\
Same formula at width 512, doses 0.25 / 0.5 / 0.75, damage = 50-step
web-loss rise (targets known) & Replay reproduces the 50-step rise
within 0.005; error at most 0.10 at every dose; smaller error than NS0
and \(a^2\) & All three seeds passed at all three doses \\
Reference maps for the stale share (registered 12/06 before running) &
Descriptive; wording fixed in advance: if NS5 lies between NS0 and the
polar factor, report it as between norm-based and direction-based
allocation & NS5 between the two, closer to the polar factor (Table
B4) \\
Other orthogonalization maps, width 512 (registered 12/06 before any
branch) & Polar Express: input minus output half-dose fraction at least
0.10 and clearing benefit at least 0.05 in each seed. Descriptive
prediction: NS7 gap at least the NS3 gap in each seed & Passed in all
three seeds (gaps 0.28--0.30, benefits 0.31--0.32); NS7 above NS3 in
each seed (Table B6) \\
OLMo-2-7B zero-shot evaluation (registered 12/06 before running) &
Descriptive; prediction: no reliably negative accuracy difference & No
accuracy interval lies below zero (Table C12) \\
Half-dose geometry on real inputs (frozen before measurement) &
Descriptive; no threshold. The failed fixed-input criterion above is
kept & Reported in full (Table B3) \\
Half-dose endpoint decomposition, width 512 (frozen before branches) &
Anchors I and O reproduce the original arms within 0.005; contrasts
reported in registered order; no threshold & Anchors within 0.0013;
length ratio 65--68\% of I $-$ O (Table C18) \\
Full-history decay, widths 512 and 2048 (frozen before branches) &
Primary estimand keep minus NS0-decay; calibration of split-keep and of
keep/clear against archived arms within 0.005, else inference paused;
1,000-update sets until eight hours & Calibration within 0.0031;
NS0-decay recovers 60--61\% at width 2048 (Table C19) \\
SmolLM2 CUSUM trigger (frozen method protocol) & No false alarm; alarm
within 10 updates; recovery at least 0.80; code cost at most 0.010; 4/4
streams & Failed (2/4) \\
SmolLM2 single needless clear & Old and Python loss change at most 0.002
on a continuation stream, 4/4 & Passed (at most 0.0016) \\
Low-dose output follow-up and NS0 after clearing (frozen before
branches) & Anchors within 0.005; accounting split and paired
differences reported; no threshold & Reported in full (Table C9) \\
Lower \(\beta\) replaces clearing, constant rate (fixed 12/30 after seed
1337, before seeds 2027 and 4242) & Retained buffer: I50 at most 0.03
above clearing at 0.95, web loss over updates 110--300 no higher, code
loss at most 0.01 higher & Passed for 0.90 and 0.80 in both new seeds \\
Lower \(\beta\) replaces clearing, anneal endpoint (same date) &
\(\beta=0.8\) retained: web loss no higher than clearing and code loss
at most 0.01 higher, three seeds & Failed: code loss 0.023--0.025
higher \\
\(\beta=0.8\) for 100 updates, then 0.95 (fixed after seed 1337's anneal
results, before these arms) & Endpoint web loss no higher than clearing
and code loss at most 0.01 higher, three seeds & Passed \\
A smaller learning rate reproduces lower \(\beta\) (same date) & Muon
rate \(\times 0.5\) or \(\times 0.7\) comes within 0.03 (web) and 0.01
(code) of \(\beta=0.8\) at the endpoint, three seeds & Neither does \\
Change or level (before these arms) & From a run pre-trained at 0.9,
lowering to 0.8 forgets less than keeping 0.9, and raising to 0.95 more
& Passed in all three seeds \\
Lower \(\beta\) travels less far (before the trajectories) & With a
cleared buffer: smaller distance at update 300 and lower cosine between
successive updates, with code loss no higher & Passed in all three
seeds \\
Lower \(\beta\) is switch specific (before these arms) & Benefit after
the switch minus benefit without a switch at least 0.02, three seeds &
Passed (0.35--0.36) \\
Early smaller learning rate (before these arms) & Muon rate \(\times
0.5\) or \(\times 0.7\) for 100 updates comes within 0.02 (web) and 0.01
(code) of the early \(\beta=0.8\) arm & Neither does \\
Shorter distance explains lower \(\beta\) (before these arms) &
\(\beta=0.95\) held to the \(\beta=0.8\) run's distance closes at least
0.75 (in part: 0.25) of the web-loss gap with code loss within 0.01 of
\(\beta=0.8\) (of \(\beta=0.95\)), three seeds & Failed in all three:
gap closed, code loss 0.03 above \(\beta=0.95\) \\
Lower \(\beta\) on SmolLM2-360M (before its arms) & \(\beta=0.8\)
retained at least as good as clearing with code cost at most 0.01;
switch-specific benefit at least 0.02; both streams &
Passed in both streams \\
Lower \(\beta\) still helps where clearing's benefit fades (before these
arms) & 3,000-update anneal and quarter replay: \(\beta=0.8\) retained at
least 0.02 below retaining at 0.95 in web loss, code loss at most 0.01
above clearing, three seeds & Failed in both: web gain held, code loss
0.017--0.022 higher \\
Lower \(\beta\) beats clearing there (same date) & Web loss saved by
\(\beta=0.8\) exceeds that saved by clearing by at least 0.02, three
seeds & Passed in both \\
Two further seeds (before any branch of seeds 2027 and 4242 was read) &
Arms at \(\beta=0.95\) and 0.8 in seeds 1234 and 3407, reported
alongside; the three-seed verdicts stand & Same verdicts \\
The new-source cost follows the learning-rate level (before these arms) &
All groups at 0.13 of the base rate: code loss of \(\beta=0.8\) retained
above 0.95 cleared, updates 200--300, three seeds & Passed \\
Restore \(\beta\) after 180 updates (same date) & Code loss at most 0.01
above clearing and web loss at least 0.02 below the 100-update restore,
three seeds & Failed: code loss 0.019--0.020 higher \\
Relative displacement predicts web loss (before these arms) & Rise at
update 300 within 0.05 of \(0.5934 + 1.9685 D/R\) for low-rate runs with
\(D/R \in [0.195,0.527]\) & Failed. One eligible run, 0.365 below prediction \\
Lower \(\beta\) from the start (before the 0.8 pre-training) &
Pre-training and continuing at 0.8: norm at the switch below that after
0.9, travel over norm within 0.02 and web-loss rise within 0.05 of 0.95
throughout, three seeds & Failed as a whole: travel over norm 0.03 lower;
norm and rise passed \\
\end{longtable}
}

\emph{Table A1. Notation.}

{\def\LTcaptype{none} 
\begin{longtable}[]{@{}
  >{\raggedright\arraybackslash}p{(\linewidth - 2\tabcolsep) * \real{0.5000}}
  >{\raggedright\arraybackslash}p{(\linewidth - 2\tabcolsep) * \real{0.5000}}@{}}
\toprule\noalign{}
\begin{minipage}[b]{\linewidth}\raggedright
Symbol
\end{minipage} & \begin{minipage}[b]{\linewidth}\raggedright
Meaning
\end{minipage} \\
\midrule\noalign{}
\endhead
\bottomrule\noalign{}
\endlastfoot
A, B; b1, b2 & web and code sources; the boundaries where A and B are
removed \\
\(L_A\), \(L_B\) & held-out losses on A and B (nats per token) \\
I50, J50 & loss rise on the removed source in the 50 steps after b1 (on
A) or b2 (on B) \\
excess & I50 (or J50) of Muon minus that of AdamW \\
benefit, code cost & endpoint old-source loss of the retained branch
minus that of the intervention branch; increase in endpoint new-source
loss \\
interaction & benefit after switching minus benefit when training
continues on the old source \\
\(M_0\), \(H_t\), \(X_{\rm live}\) & buffer at the switch; its remaining
part \(\beta^{t+2}M_0\) in the Newton--Schulz input \(t\) updates later;
the part of the same run's input built from post-switch gradients \\
\(\Phi\), NS5, NS0 & update map with five Newton--Schulz iterations; NS0
is normalization only \\
state (input) dose \(a\) & stored buffer multiplied by \(a\) at the
switch \\
update (output) dose $\lambda$ & history's contribution to every update
multiplied by $\lambda$ \\
\(D_t(a)\), \(q_t\) & change of the update caused by \(a\) times the
history; \(\lVert D_t(1/2)\rVert/\lVert D_t(1)\rVert\) \\
\(P(a)\) & predicted fraction of the damage left by a state dose
(Appendix B.3) \\
\(N\), \(H\), \(\rho(a)\) & live input and stale part in the
proposition; Frobenius norm of \(N+aH\) (the normalizer) \\
\(E\) & half-dose deviation \(D(1/2)-D(1)/2\) \\
NS0-decay & counterfactual arm: native direction, stale-response length
decaying as under NS0 (Section 5.4) \\
\(T\) & endpoint, 300 updates after \(b_1\) \\
(R), \textdagger{} & registered decision; value from discovery seed 1337 only \\
\end{longtable}
}

\section{Theory and mechanism
details}\label{theory-and-mechanism-details}

\subsection{B.1 Proposition and proof}\label{b.1-proposition-and-proof}

\textbf{Proposition 1 (orthogonal blocks).} Let
\(\Phi(X)=U f(\Sigma/\lVert X\rVert_F)V^\top\) for \(X=U\Sigma V^\top\),
where \(f=p^{\circ k}\) acts on each singular value. Let
\(N=U_N\Sigma_NV_N^\top\) and \(H=U_H\Sigma_HV_H^\top\) be compact SVDs
with \(U_N^\top U_H=0\) and \(V_N^\top V_H=0\), and let
\(\rho(a)=(\lVert N\rVert_F^2+a^2\lVert H\rVert_F^2)^{1/2}\). Then for
every \(a>0\)
\[D(a)=\Phi(N+aH)-\Phi(N)=U_N\big[f(\Sigma_N/\rho(a))-f(\Sigma_N/\rho(0))\big]V_N^\top+U_Hf(a\Sigma_H/\rho(a))V_H^\top ,\]
and the two terms are orthogonal in the Frobenius inner product.

\emph{Proof.} Each Newton--Schulz iteration
\(X\mapsto AX+B(XX^\top)X+C(XX^\top)^2X\) maps every singular value
\(\sigma\) to \(p(\sigma)\) and keeps the singular vectors, so \(k\)
iterations after Frobenius normalization compute \(\Phi\) (ignoring the
small regularizer). Since \(U_N^\top U_H=0\) and \(V_N^\top V_H=0\), the
factorization
\(N+aH=[U_N\;U_H]\,\mathrm{diag}(\Sigma_N,a\Sigma_H)\,[V_N\;V_H]^\top\)
is itself a compact SVD, because both factor matrices have orthonormal
columns. Hence \(\lVert N+aH\rVert_F=\rho(a)\) and
\[\Phi(N+aH)=U_Nf(\Sigma_N/\rho(a))V_N^\top+U_Hf(a\Sigma_H/\rho(a))V_H^\top .\]
Subtracting \(\Phi(N)=U_Nf(\Sigma_N/\rho(0))V_N^\top\) gives the
expression. The two terms have orthogonal column spaces, so
\(\lVert D(a)\rVert^2=\lVert f(\Sigma_N/\rho(a))-f(\Sigma_N/\rho(0))\rVert^2+\lVert f(a\Sigma_H/\rho(a))\rVert^2\).
\(\square\)

\textbf{Inputs that are not orthogonal.} For any map \(\Phi\) and any
real inputs, write \(F(a)=\Phi(N+aH)\). The half-dose deviation
\(E=F(1/2)-[F(0)+F(1)]/2=D(1/2)-D(1)/2\) is a finite difference that
requires no rank, gap or orthogonality condition, and with native BF16
kernels it can be computed exactly from three outputs. If \(F\) is twice
continuously differentiable along the segment,
\(E=-\tfrac12\int_0^1\min(t,1-t)\,F''(t)\,dt\), so \(E\) measures the
curvature of the map along the stale direction. We report its signed
coefficient along \(D(1)\),
\(\langle E,D(1)\rangle/\lVert D(1)\rVert^2\), and its orthogonal norm
relative to \(\lVert D(1)\rVert\), summed over blocks after the
per-matrix step scale (Table B3). The identity says how to measure the
difference, not its sign or size.

\subsection{B.2 Two regimes and a finite-step
bound}\label{b.2-two-regimes-and-a-finite-step-bound}

\textbf{Small-signal bound.} Let \(p(z)=Az-Bz^3+Cz^5\) with the
implemented coefficients. For \(z>0\) and \(A^{j-1}z\leq1/4\), each
iterate entering \(p\) stays in \([0,1/4]\), where \(0<p(z)\leq Az\),
and the product of the per-iteration factors \(1-(B/A)u^2+(C/A)u^4\)
gives
\[0\leq1-\frac{p^{\circ j}(z)}{A^jz}\leq \frac{B}{A}\frac{A^{2j}-1}{A^2-1}z^2 .\]
For orthogonal singular directions this applies to the normalized
historical mode, \(z=a s/(\sqrt{n^2+a^2s^2}+\epsilon)\).

\textbf{Regime (i), linear.} If every entry of \(a\Sigma_H/\rho(a)\) and
of \(\Sigma_H/\rho(1)\) lies where \(f(z)=A^kz\,(1-\delta(z))\) with
\(0\le\delta(z)\le\bar\delta\), the historical term at \(a=1/2\) is
between \(\tfrac12(1-\bar\delta)\rho(1)/\rho(1/2)\) and
\(\tfrac{1}{2(1-\bar\delta)}\rho(1)/\rho(1/2)\) times its value at
\(a=1\), and the first term changes only through
\(\rho(a)-\rho(0)=O(a^2\lVert H\rVert^2/\lVert N\rVert)\). When
\(\lVert H\rVert\ll\lVert N\rVert\) this gives
\(q=\lVert D(1/2)\rVert/\lVert D(1)\rVert\approx 1/2\).

\textbf{Regime (ii), saturated.} Outside that range, the response of the
historical term to halving is set by \(f(z/2)/f(z)\) at fixed \(\rho\).
Saturation of this term alone does not make \(D(a)\) dose-independent,
because the modulation term also changes with \(a\) and its sign is not
fixed. Table B1 lists the numbers for the implemented quintic with
\(k=5\). Because \(p\) is not monotone beyond \(z\approx 0.55\), \(q\)
is not bounded by 1 in general; along our trajectories it never exceeded
0.98.

\emph{Table B1. The implemented five-step map \(f=p^{\circ5}\)
(\(A=3.4445\)). A linear map gives \(f(z/2)/f(z)=1/2\).}

{\def\LTcaptype{none} 
\begin{longtable}[]{@{}lll@{}}
\toprule\noalign{}
Quantity & Range of \(z\) & Value \\
\midrule\noalign{}
\endhead
\bottomrule\noalign{}
\endlastfoot
\(f(z)/(A^5z)\) & \(z\) = 0.0005 / 0.001 / 0.002 & 0.993 / 0.970 /
0.887 \\
image \(f([0.01,1])\) & \([0.01, 1]\) & \([0.68, 1.13]\) \\
\(f(z/2)/f(z)\) & \([0.0005, 0.004]\) & \([0.50, 0.72]\) \\
\(f(z/2)/f(z)\) & \([0.02, 1]\) & \([0.60, 1.63]\), median 0.99 \\
\end{longtable}
}

\textbf{What the proposition does not claim.} Real live and historical
inputs are not exactly orthogonal, the live input depends on past
updates, and the square law linking applied change to endpoint damage is
empirical. The tests in Section 5.4 therefore evaluate the actual map on
the actual inputs; the proposition only explains why the result should
lie well above the linear value.

\textbf{Normalization alone.} For real-arithmetic Frobenius
normalization \(\Psi\), the response is determined by
\(\lVert N\rVert\), \(\lVert S\rVert\) and \(\langle N,S\rangle\), since
\(\lVert N+aS\rVert^2=\lVert N\rVert^2+2a\langle N,S\rangle+a^2\lVert S\rVert^2\).
Aggregated over blocks, this expression approximates the BF16 NS0
responses with maximum absolute error below 0.0016. When
\(a\lVert S\rVert\gg\lVert N\rVert\), the normalized mixture stays close
to the historical direction although \(a\) has decreased, so
normalization alone can also saturate.

\textbf{A local model.} For a smooth approximation of the training
trajectory \(W_T(\lambda)\), the first two derivatives of endpoint loss
in the output dose $\lambda$ at zero are \(\nabla L_A\!\cdot W_T'\) and
\(W_T'^{\top}H_AW_T'+\nabla L_A\!\cdot W_T''\). A near-quadratic dose
curve is consistent with a small first-order term, but the second-order
coefficient also contains trajectory curvature, which the finite-dose
curves do not separate.

\subsection{B.3 Mechanism
measurements}\label{b.3-mechanism-measurements}

All measurements below are conditional on a fixed live input, a frozen
checkpoint or a tracked trajectory, and none of them identifies on its
own the share of 300-update forgetting mediated by Newton--Schulz
iteration. Registered decisions are marked (R).

\emph{Table B2. Mechanism measurements. Width 2048 has three seeds
unless stated.}

{\def\LTcaptype{none} 
\begin{longtable}[]{@{}
  >{\raggedright\arraybackslash}p{(\linewidth - 4\tabcolsep) * \real{0.3333}}
  >{\raggedright\arraybackslash}p{(\linewidth - 4\tabcolsep) * \real{0.3333}}
  >{\raggedright\arraybackslash}p{(\linewidth - 4\tabcolsep) * \real{0.3333}}@{}}
\toprule\noalign{}
\begin{minipage}[b]{\linewidth}\raggedright
Measurement
\end{minipage} & \begin{minipage}[b]{\linewidth}\raggedright
Setting
\end{minipage} & \begin{minipage}[b]{\linewidth}\raggedright
Result
\end{minipage} \\
\midrule\noalign{}
\endhead
\bottomrule\noalign{}
\endlastfoot
Stale share of the input, \(\lVert H_t\rVert/\lVert X_{\rm keep}\rVert\)
& width 2048 & 0.63 at the switch; 0.31, 0.14, 0.05 after 10, 30, 50
updates \\
Relative update change,
\(\lVert\Phi(X_{\rm keep})-\Phi(X_{\rm live})\rVert/\lVert\Phi(X_{\rm keep})\rVert\)
& width 2048 & 1.07; 0.94, 0.54, 0.21; 2.7--3.0 times the input share at
update 10 (R: at least 2) \\
Same two ratios over 30 updates & width 512 & input share 0.47 $\to$ 0.09;
update change 1.13 $\to$ 0.39 \\
Relative counterfactual update change at step 20 (R) & width 512 & Muon
0.767, 0.758, 0.755; AdamW about 0.16, 0.15, 0.18 \\
Clearing 10 / 30 updates late, fraction of benefit kept & Muon, width
2048 & 0.99, 0.97, 0.97 (R: at least 0.6) / 0.69, 0.64, 0.67; excess at
update 10 (+0.042) shrinks to +0.011 by update 30 \\
Clearing 10 updates late & AdamW, width 2048 & 0.86, 0.74, 0.79
(predicted at most 0.5; failed) \\
Removing only the pre-switch component at update 10 / 30 & width 2048 &
Muon 91.5\%, 92.2\%, 92.0\% / 57--60\%; AdamW 72.5\%, 65.5\%, 59.7\% /
8--15\% \\
Frozen-checkpoint probe: stale part of the orthogonalized update vs.~the
same momentum mapped linearly & width 2048, \(a\) = 0.25 / 0.1 &
web-loss rise 2.2--3.7 / 3.4--5.6 times larger; random-subspace controls
inconclusive \\
Fixed Python validation inputs, NS5 vs.~NS0 at \(k=20\) (R) & 6 inputs &
both retain about 1.000 of the full-dose response; \(K_5-K_0\) from
$-$0.00031 to +0.00013 (threshold 0.10, failed in all six); inputs needed
extreme clipping (old-to-live norm ratios 2,453--40,386) \\
Same six inputs after the embedding repair (R, re-run) & 14--20 rows
repaired per batch & NS0 0.423--0.442, NS5 0.863--0.884; \(K_5-K_0\)
0.432--0.449 (passed in all six); clipping factors 0.17--0.25 \\
Fixed web / WikiText inputs, extra retention of NS5 over NS0 at \(k=20\)
& descriptive & 0.111--0.113 / 0.347--0.367; Python inputs at \(k=200\):
0.373--0.639 \\
Actual first training batch, relative response at \(k=20\) & 3 seeds &
NS0 0.426--0.445, NS1 0.444--0.467, NS3 0.504--0.535, NS5 0.894--0.919,
NS7 0.930--0.937; truncated polar 0.949--0.952 (gradient norms
7.63--7.72) \\
Fixed-state response at updates 10 / 30 / 50 / 100 & replays within
0.0011 & NS5 0.898--0.919 / 0.469--0.484 / 0.185--0.189 /
0.0273--0.0277; NS0 0.647--0.661 / 0.239--0.240 / 0.0868--0.0873 /
0.0080--0.0083 \\
Clearing only attention / only MLP matrices: fraction of the full-clear
I50 reduction (all arms at microbatch 4) & width 512, seeds 1337, 2027,
4242 & 0.598, 0.602, 0.608 / 0.672, 0.671, 0.608; attention holds 33\%
of hidden-matrix parameters \\
Persistence: sum of normalized NS5 response over 100 updates & 3 tracked
runs & 33.12--34.02, against 19.88 for a fixed linear map \\
Output contribution decaying as \(\beta^t\) from full strength & width
2048 & 17.4--17.9\% of the endpoint gap remains; code cost
0.0003--0.0019 \\
Early vs.~late dose schedule, late minus early web loss (R: at least
+0.01) & 3 seeds; rescaled follow-up 2 seeds & $-$0.0121, $-$0.0104, $-$0.0108
(late arm received 53--57\% of the dose); rescaled +0.00979, +0.00743;
failed \\
Terminal weights: half-dose vs.~half of full-dose displacement (R:
deviation at most 0.20) & seed 1337 & cosine 0.718, deviation 0.973
(failed); weight midpoint web loss 3.53229 vs.~3.53083 at the half-dose
endpoint \\
\end{longtable}
}

\emph{Table B3. Half-dose geometry on real inputs (native BF16 kernels,
three seeds per width, descriptive; frozen before measurement). Norm
ratio \(\lVert D(1/2)\rVert/\lVert D(1)\rVert\); parallel and orthogonal
parts of \(E=D(1/2)-D(1)/2\) relative to \(D(1)\) for NS5.}

{\def\LTcaptype{none} 
\begin{longtable}[]{@{}
  >{\raggedright\arraybackslash}p{(\linewidth - 8\tabcolsep) * \real{0.2000}}
  >{\raggedright\arraybackslash}p{(\linewidth - 8\tabcolsep) * \real{0.2000}}
  >{\raggedright\arraybackslash}p{(\linewidth - 8\tabcolsep) * \real{0.2000}}
  >{\raggedright\arraybackslash}p{(\linewidth - 8\tabcolsep) * \real{0.2000}}
  >{\raggedright\arraybackslash}p{(\linewidth - 8\tabcolsep) * \real{0.2000}}@{}}
\toprule\noalign{}
\begin{minipage}[b]{\linewidth}\raggedright
Input
\end{minipage} & \begin{minipage}[b]{\linewidth}\raggedright
NS0 norm ratio
\end{minipage} & \begin{minipage}[b]{\linewidth}\raggedright
NS5 norm ratio
\end{minipage} & \begin{minipage}[b]{\linewidth}\raggedright
NS5 parallel coefficient
\end{minipage} & \begin{minipage}[b]{\linewidth}\raggedright
NS5 orthogonal part
\end{minipage} \\
\midrule\noalign{}
\endhead
\bottomrule\noalign{}
\endlastfoot
Width 2048, first training batch & 0.577--0.597 & 0.951--0.963 &
0.408--0.423 & 0.275--0.285 \\
Width 2048, two registered validation batches & 0.9998--1.0000 &
0.9999--1.0001 & 0.4999--0.5000 & 0.009--0.011 \\
Width 512, update 1 & 0.564--0.571 & 0.933--0.941 & 0.389--0.397 &
0.279--0.284 \\
Width 512, update 10 & 0.512 & 0.750--0.763 & 0.194--0.206 &
0.284--0.289 \\
Width 512, update 25 & 0.502 & 0.576--0.582 & 0.049--0.054 &
0.174--0.177 \\
Width 512, update 50 & 0.506--0.507 & 0.560--0.561 & 0.004 &
0.244--0.248 \\
\end{longtable}
}

The validation batches are the extremely clipped inputs of Table B2;
there the stale input dominates and both maps saturate, so they remain a
counterexample to saturation being specific to five iterations.

\textbf{Extreme validation gradients.} On seed 1337, each extreme Python
validation gradient traced to one microbatch and one input-embedding row
that was absent from the 1.5B-token web stream (RMS near
\(3.5\times10^{-9}\), consistent with weight decay of an untouched row).
Rescaling only that row on a diagnostic copy reduced the microbatch
gradient norms from \(2.13\times10^5\) and \(3.70\times10^6\) to 5.92
and 7.13.

\emph{Table B4. Reference maps for the stale share (width 2048;
registered before running, descriptive). Each cell gives, on the same
inputs, the stale share of the input and the relative change the stale
part makes to the update under NS0, NS5 and the exact polar factor
\(UV^\top\) (fp32 SVD), summed over blocks as in Table B2. Last column:
replay minus original endpoint web loss.}

{\def\LTcaptype{none} 
\begin{longtable}[]{@{}
  >{\raggedright\arraybackslash}p{(\linewidth - 10\tabcolsep) * \real{0.1667}}
  >{\raggedright\arraybackslash}p{(\linewidth - 10\tabcolsep) * \real{0.1667}}
  >{\raggedright\arraybackslash}p{(\linewidth - 10\tabcolsep) * \real{0.1667}}
  >{\raggedright\arraybackslash}p{(\linewidth - 10\tabcolsep) * \real{0.1667}}
  >{\raggedright\arraybackslash}p{(\linewidth - 10\tabcolsep) * \real{0.1667}}
  >{\raggedright\arraybackslash}p{(\linewidth - 10\tabcolsep) * \real{0.1667}}@{}}
\toprule\noalign{}
\begin{minipage}[b]{\linewidth}\raggedright
Seed
\end{minipage} & \begin{minipage}[b]{\linewidth}\raggedright
Update 0: input / NS0 / NS5 / polar
\end{minipage} & \begin{minipage}[b]{\linewidth}\raggedright
Update 10
\end{minipage} & \begin{minipage}[b]{\linewidth}\raggedright
Update 30
\end{minipage} & \begin{minipage}[b]{\linewidth}\raggedright
Update 50
\end{minipage} & \begin{minipage}[b]{\linewidth}\raggedright
Replay error
\end{minipage} \\
\midrule\noalign{}
\endhead
\bottomrule\noalign{}
\endlastfoot
1337 & 0.63 / 0.69 / 1.07 / 1.34 & 0.31 / 0.33 / 0.94 / 1.09 & 0.14 /
0.14 / 0.54 / 0.71 & 0.05 / 0.05 / 0.21 / 0.34 & 0.0001 \\
2027 & 0.58 / 0.64 / 1.06 / 1.34 & 0.38 / 0.40 / 1.00 / 1.16 & 0.12 /
0.13 / 0.52 / 0.69 & 0.05 / 0.05 / 0.19 / 0.32 & 0.0002 \\
4242 & 0.65 / 0.72 / 1.08 / 1.34 & 0.32 / 0.35 / 0.96 / 1.11 & 0.12 /
0.12 / 0.49 / 0.66 & 0.05 / 0.05 / 0.20 / 0.33 & 0.0003 \\
\end{longtable}
}

\emph{Table B5. Fraction of the damage left by input-side doses:
measured, and predicted by the formula of Appendix B.3 (NS5), by
normalization alone (NS0) and by the linear map (\(a^2\)). Width 2048
and SmolLM2 use the endpoint web or ClimbMix gap; width 512 uses the
50-step rise. Rows marked blind were measured after the predictions were
recorded. Mean absolute errors over the 13 earlier values: NS5 0.026,
NS0 0.264, \(a^2\) 0.295, \(a\) 0.074, fitted \(a^{0.79}\) 0.025. Over
the six blind values: NS5 0.031, NS0 0.113, \(a^2\) 0.123, \(a\) 0.033,
\(a^{0.792}\) 0.017.}

{\def\LTcaptype{none} 
\begin{longtable}[]{@{}
  >{\raggedright\arraybackslash}p{(\linewidth - 10\tabcolsep) * \real{0.1667}}
  >{\raggedright\arraybackslash}p{(\linewidth - 10\tabcolsep) * \real{0.1667}}
  >{\raggedright\arraybackslash}p{(\linewidth - 10\tabcolsep) * \real{0.1667}}
  >{\raggedright\arraybackslash}p{(\linewidth - 10\tabcolsep) * \real{0.1667}}
  >{\raggedright\arraybackslash}p{(\linewidth - 10\tabcolsep) * \real{0.1667}}
  >{\raggedright\arraybackslash}p{(\linewidth - 10\tabcolsep) * \real{0.1667}}@{}}
\toprule\noalign{}
\begin{minipage}[b]{\linewidth}\raggedright
Setting
\end{minipage} & \begin{minipage}[b]{\linewidth}\raggedright
Dose \(a\)
\end{minipage} & \begin{minipage}[b]{\linewidth}\raggedright
Measured
\end{minipage} & \begin{minipage}[b]{\linewidth}\raggedright
NS5
\end{minipage} & \begin{minipage}[b]{\linewidth}\raggedright
NS0
\end{minipage} & \begin{minipage}[b]{\linewidth}\raggedright
\(a^2\)
\end{minipage} \\
\midrule\noalign{}
\endhead
\bottomrule\noalign{}
\endlastfoot
Width 2048, seed 2027 & 0.5 & 0.629 & 0.599 & 0.301 & 0.25 \\
Width 2048, seed 4242 & 0.5 & 0.609 & 0.592 & 0.316 & 0.25 \\
SmolLM2, stream 8128 & 0.5 & 0.512 & 0.504 & 0.285 & 0.25 \\
SmolLM2, stream 9967 & 0.5 & 0.512 & 0.478 & 0.308 & 0.25 \\
Width 512, seed 1337 & 0.25 / 0.5 / 0.75 & 0.314 / 0.581 / 0.807 & 0.269
/ 0.564 / 0.802 & 0.070 / 0.274 / 0.592 & 0.063 / 0.25 / 0.563 \\
Width 512, seed 2027 & 0.25 / 0.5 / 0.75 & 0.332 / 0.598 / 0.812 & 0.279
/ 0.576 / 0.809 & 0.071 / 0.275 / 0.593 & 0.063 / 0.25 / 0.563 \\
Width 512, seed 4242 & 0.25 / 0.5 / 0.75 & 0.337 / 0.597 / 0.817 & 0.274
/ 0.567 / 0.804 & 0.071 / 0.276 / 0.594 & 0.063 / 0.25 / 0.563 \\
Width 512, seed 1337, blind & 0.1 / 0.9 & 0.126 / 0.926 & 0.075 / 0.925
& 0.011 / 0.828 & 0.01 / 0.81 \\
Width 512, seed 2027, blind & 0.1 / 0.9 & 0.141 / 0.930 & 0.079 / 0.928
& 0.011 / 0.828 & 0.01 / 0.81 \\
Width 512, seed 4242, blind & 0.1 / 0.9 & 0.144 / 0.933 & 0.079 / 0.925
& 0.011 / 0.829 & 0.01 / 0.81 \\
\end{longtable}
}

\textbf{A damage formula.} The proposition describes one update. To
predict the damage left by an input dose \(a\) after a whole anneal, we
add an empirical observation from Section 5.4 of the main text: damage
grows roughly with the square of the output dose. Weighting each update
by \(w_t\), the squared step factor \((\eta_t c)^2\) of the matrix, this
gives the model
\[P(a)=\sum_t w_t\lVert D_t(a)\rVert_F^2\Big/\sum_t w_t\lVert D_t(1)\rVert_F^2 ,\tag{9}\]
the predicted fraction of the damage that remains; an output dose $\lambda$
leaves \(\lambda^2\). This is a model, not a theorem, and it has no
fitted parameter. It sums squared per-update changes, so it ignores
correlations between updates and the feedback of each change on later
gradients, and we evaluate \(D_t\) along the retained trajectory rather
than each dose branch's own.

\begin{figure}[htbp]
\centering
\includegraphics[width=0.45\linewidth]{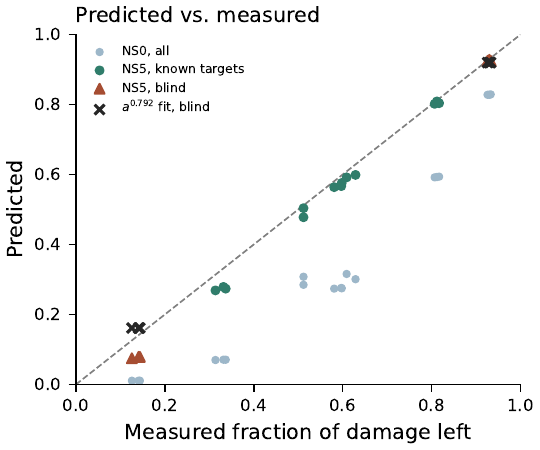}
\caption{Predicted against measured fraction of damage left by input doses (Table B5): the formula of Appendix B.3 on the 13 targets known before computation (circles) and at the two blind doses 0.1 and 0.9 (triangles), the power law $a^{0.792}$ fitted to the known targets (crosses), and normalization alone, NS0 (pale dots). The dashed line is perfect prediction. The formula is close at high doses and biased low at small doses, where the fitted power law is closer.}
\label{fig:formula}
\end{figure}

\textbf{Formula tests in detail.} At width 512, with the 50-update
web-loss rise as the damage and doses 0.25, 0.5 and 0.75, the
predictions are 0.27--0.28, 0.56--0.58 and 0.80--0.81 (measured
0.31--0.34, 0.58--0.60 and 0.81--0.82); NS0 gives 0.07, 0.27 and 0.59,
essentially \(a^2\), because normalization alone saturates only when the
old component dominates the input norm. Replays matched the original
endpoints within 0.0006. On the 13 known targets, \(P=a\) has a mean
absolute error of 0.074 against 0.026 for the formula. A power law
fitted to the same values (\(\gamma=0.79\)) reaches 0.025, but it
predicts 0.578 for every half dose, whereas the measured half doses
differ between implementations; in a retrospective leave-one-setting-out
comparison, the power law fitted to two settings errs by 0.079, 0.050
and 0.020 on the held-out SmolLM2, width-2048 and width-512 settings,
against 0.021, 0.024 and 0.028 for the formula. In the blind test (doses
0.1 and 0.9, predictions and four frozen baselines NS0, \(a^2\), \(a\)
and \(a^{0.792}\) recorded before any branch ran), the formula was
within 0.008 at 0.9 but predicted 0.075--0.079 against measured
0.126--0.144 at 0.1. Its mean error, 0.031, was barely below that of
\(P=a\) (0.033) and above that of the fitted power law (0.017), so the
second registered criterion failed. A follow-up branch with output dose
\(\lambda=\sqrt{P}\) splits the low-dose miss into a square-law error of
0.016--0.043 and an input--output remainder of 0.022--0.038 (Table C9).

\emph{Table B6. Other orthogonalization maps after the switch (width
512; branched from the same pre-switch snapshots, which all used NS5;
registered before any branch ran). Damage is the 50-update web-loss
rise. Benefit is keep minus clear; the fractions are the damage left by
the input and output half-doses (Eq. 7). Polar Express uses the
five-step polynomial of Amsel et al.~(2025). The NS5 rows reproduce the
earlier input half-doses (Table B5) within 0.005.}

{\def\LTcaptype{none} 
\begin{longtable}[]{@{}
  >{\raggedright\arraybackslash}p{(\linewidth - 10\tabcolsep) * \real{0.1667}}
  >{\raggedright\arraybackslash}p{(\linewidth - 10\tabcolsep) * \real{0.1667}}
  >{\raggedright\arraybackslash}p{(\linewidth - 10\tabcolsep) * \real{0.1667}}
  >{\raggedright\arraybackslash}p{(\linewidth - 10\tabcolsep) * \real{0.1667}}
  >{\raggedright\arraybackslash}p{(\linewidth - 10\tabcolsep) * \real{0.1667}}
  >{\raggedright\arraybackslash}p{(\linewidth - 10\tabcolsep) * \real{0.1667}}@{}}
\toprule\noalign{}
\begin{minipage}[b]{\linewidth}\raggedright
Map
\end{minipage} & \begin{minipage}[b]{\linewidth}\raggedright
Seed
\end{minipage} & \begin{minipage}[b]{\linewidth}\raggedright
Clearing benefit
\end{minipage} & \begin{minipage}[b]{\linewidth}\raggedright
Input half-dose
\end{minipage} & \begin{minipage}[b]{\linewidth}\raggedright
Output half-dose
\end{minipage} & \begin{minipage}[b]{\linewidth}\raggedright
Gap
\end{minipage} \\
\midrule\noalign{}
\endhead
\bottomrule\noalign{}
\endlastfoot
NS5 & 1337 & 0.277 & 0.586 & 0.281 & 0.305 \\
NS5 & 2027 & 0.286 & 0.599 & 0.295 & 0.304 \\
NS5 & 4242 & 0.288 & 0.595 & 0.311 & 0.283 \\
Polar Express & 1337 & 0.314 & 0.598 & 0.295 & 0.303 \\
Polar Express & 2027 & 0.321 & 0.589 & 0.294 & 0.295 \\
Polar Express & 4242 & 0.315 & 0.593 & 0.313 & 0.281 \\
NS7 & 1337 & 0.276 & 0.574 & 0.282 & 0.292 \\
NS7 & 2027 & 0.283 & 0.586 & 0.288 & 0.298 \\
NS7 & 4242 & 0.287 & 0.587 & 0.314 & 0.274 \\
NS3 & 1337 & 0.223 & 0.474 & 0.315 & 0.159 \\
NS3 & 2027 & 0.230 & 0.483 & 0.318 & 0.165 \\
NS3 & 4242 & 0.241 & 0.495 & 0.360 & 0.135 \\
\end{longtable}
}

\section{Additional experimental
results}\label{additional-experimental-results}

\subsection{Forgetting at width 512 and across
widths}\label{forgetting-at-width-512-and-across-widths}

\emph{Table C1. Forgetting of the removed source at width 512 (three
seeds; $\pm$ is the s.d. across seeds).}

{\def\LTcaptype{none} 
\begin{longtable}[]{@{}
  >{\raggedright\arraybackslash}p{(\linewidth - 12\tabcolsep) * \real{0.1429}}
  >{\raggedright\arraybackslash}p{(\linewidth - 12\tabcolsep) * \real{0.1429}}
  >{\raggedright\arraybackslash}p{(\linewidth - 12\tabcolsep) * \real{0.1429}}
  >{\raggedright\arraybackslash}p{(\linewidth - 12\tabcolsep) * \real{0.1429}}
  >{\raggedright\arraybackslash}p{(\linewidth - 12\tabcolsep) * \real{0.1429}}
  >{\raggedright\arraybackslash}p{(\linewidth - 12\tabcolsep) * \real{0.1429}}
  >{\raggedright\arraybackslash}p{(\linewidth - 12\tabcolsep) * \real{0.1429}}@{}}
\toprule\noalign{}
\begin{minipage}[b]{\linewidth}\raggedright
\end{minipage} & \begin{minipage}[b]{\linewidth}\raggedright
L\_A(b1)
\end{minipage} & \begin{minipage}[b]{\linewidth}\raggedright
I50
\end{minipage} & \begin{minipage}[b]{\linewidth}\raggedright
J50
\end{minipage} & \begin{minipage}[b]{\linewidth}\raggedright
L\_B(b2)
\end{minipage} & \begin{minipage}[b]{\linewidth}\raggedright
final L\_A
\end{minipage} & \begin{minipage}[b]{\linewidth}\raggedright
final L\_B
\end{minipage} \\
\midrule\noalign{}
\endhead
\bottomrule\noalign{}
\endlastfoot
AdamW & 4.069 & 0.543 $\pm$ 0.030 & 0.233 & 1.490 & 3.975 & 2.861 \\
Muon & 3.924 & 0.681 $\pm$ 0.015 & 0.428 & 1.391 & 3.873 & 2.892 \\
Muon $-$ AdamW & $-$0.145 & \textbf{+0.139 $\pm$ 0.033} & \textbf{+0.195 $\pm$
0.007} & $-$0.099 & $-$0.102 & +0.031 \\
\end{longtable}
}

\emph{Table C2. I50 by width (seed 1337). Widths up to 1024 train on
400M tokens; width 2048 trains on 3B tokens.}

{\def\LTcaptype{none} 
\begin{longtable}[]{@{}
  >{\raggedright\arraybackslash}p{(\linewidth - 10\tabcolsep) * \real{0.1667}}
  >{\raggedright\arraybackslash}p{(\linewidth - 10\tabcolsep) * \real{0.1667}}
  >{\raggedright\arraybackslash}p{(\linewidth - 10\tabcolsep) * \real{0.1667}}
  >{\raggedright\arraybackslash}p{(\linewidth - 10\tabcolsep) * \real{0.1667}}
  >{\raggedright\arraybackslash}p{(\linewidth - 10\tabcolsep) * \real{0.1667}}
  >{\raggedright\arraybackslash}p{(\linewidth - 10\tabcolsep) * \real{0.1667}}@{}}
\toprule\noalign{}
\begin{minipage}[b]{\linewidth}\raggedright
width
\end{minipage} & \begin{minipage}[b]{\linewidth}\raggedright
non-embedding params
\end{minipage} & \begin{minipage}[b]{\linewidth}\raggedright
AdamW I50
\end{minipage} & \begin{minipage}[b]{\linewidth}\raggedright
Muon I50
\end{minipage} & \begin{minipage}[b]{\linewidth}\raggedright
excess
\end{minipage} & \begin{minipage}[b]{\linewidth}\raggedright
Muon $\div$ AdamW
\end{minipage} \\
\midrule\noalign{}
\endhead
\bottomrule\noalign{}
\endlastfoot
256 & 6M & 0.651 & 0.825 & 0.174 & 1.27 \\
512 & 26M & 0.567 & 0.670 & 0.103 & 1.18 \\
768 & 57M & 0.446 & 0.669 & 0.224 & 1.50 \\
1024 & 101M & 0.437 & 0.610 & 0.173 & 1.40 \\
2048 & 405M & 0.144\textdagger{} & 0.345\textdagger{} & 0.201\textdagger{} & 2.40\textdagger{} \\
\end{longtable}
}

Notes on Tables C1 and C2:

\begin{itemize}
\tightlist
\item
  Source A returns in the last quarter, and Muon ends 0.102 below AdamW
  on it. Source B does not return: Muon begins the last quarter 0.099
  ahead on code and ends 0.031 behind (worse in two of three seeds).
\item
  Equalizing the pre-switch loss (Muon switching at step 1,800, loss
  4.078 vs.~AdamW's 4.077 at 3,052) leaves an excess of 0.147. Switching
  both at step 1,800 leaves 0.106 (seed 1337).
\item
  In the mixture variant (50\% A and 50\% B in the second quarter), the
  excess at b2, where code drops from 50\% to 0\%, is 0.235 (J50 0.452
  vs.~0.217).
\item
  At equal progress at width 512, Muon forgets less while code loss is
  high (by 0.08--0.15 at \(L_B\geq2.5\)), about the same at 2.3, more at
  2.0--2.2 (up to +0.10) and less at 1.9; over the whole code phase both
  forget the same amount (\(F_A\) differs by 0.001).
\item
  With the Muon learning rate halved (three seeds), the excess is 0.108
  and clearing removes 2.8 times it (R; both predictions held).
\item
  Longer anneals shrink the clearing benefit approximately as
  \(0.26\,e^{-N/378}\) for \(N\) anneal steps at width 512.
\end{itemize}

\textbf{Partial removal (width 512, three seeds).} When the old source
drops from 100\% to 50\% of each batch instead of to 0\%, both
optimizers forget equally (excess $-$0.0002). Keeping \(k\) of every 64
sequences from the old source shrinks the excess quickly: 0.139, 0.082,
0.054, 0.033, 0.002 and 0.000 for \(k\) = 0, 1, 3, 6, 16 and 32.

\subsection{Interventions at width
512}\label{interventions-at-width-512}

\emph{Table C3. I50 after interventions at b1, width 512. Three-seed
means unless marked (s) for seed 1337 only.}

{\def\LTcaptype{none} 
\begin{longtable}[]{@{}lll@{}}
\toprule\noalign{}
intervention at b1 & Muon I50 & AdamW I50 \\
\midrule\noalign{}
\endhead
\bottomrule\noalign{}
\endlastfoot
none & 0.681 & 0.543 \\
clear the first moment & \textbf{0.397} & \textbf{0.337} \\
clear it 10 steps after the switch & 0.387 & -- \\
clear it 30 steps after the switch & 0.535 & -- \\
scale the first moment by 0.25 & 0.490 & 0.352 \\
scale the first moment by 0.5 & 0.565 & 0.399 \\
full optimizer reset & 0.579 & 0.713 (s) \\
fresh state for Muon's AdamW part only & 0.825 (s) & -- \\
clear the first moment and restart bias correction & -- & 0.644 (s) \\
\end{longtable}
}

Notes on Table C3:

\begin{itemize}
\tightlist
\item
  Clearing at b1 removes 108\%\textdagger{} of Muon's excess at width 2048 (I50
  0.345\textdagger{} $\to$ 0.128\textdagger{}) and 143--269\% at widths 256--1024. Clearing at both
  boundaries lowers Muon's J50 from 0.428 to 0.231, leaves the final
  loss on A unchanged ($-$0.0001) and lowers the final loss on B by 0.056,
  turning Muon's final code deficit into a lead of 0.024 over plain
  AdamW (2.837 vs.~2.861).
\item
  At every matched code-loss level from 3.2 to 1.9, clearing lowers the
  rise of \(L_A\): by 0.06--0.31 for Muon (every seed and level) and
  0.13--0.27 for AdamW (seed means). Cleared Muon is still 0.054 worse
  than cleared AdamW on A after the 300-step anneal at width 2048 (seed
  1337\textdagger{}) and 0.022 better on B.
\item
  A fresh second moment makes the first update after the switch about
  four times larger (hidden update norm 4.94 vs.~1.28), and restarting
  bias correction gives 9.1. In the annealing setting a full reset
  raises the final loss on the removed source by 0.19 (Muon) and 0.27
  (AdamW).
\item
  With both optimizers cleared at every boundary, Muon's excess is
  +0.061 on I50 and +0.088 on J50 (vs.~+0.139 and +0.195), so stale
  momentum accounts for 56\% and 55\% of the excess at width 512 and
  62\%\textdagger{} at width 2048 (residual 0.076\textdagger{}).
\item
  Clearing 3 or 10 steps late keeps the full benefit (R = 1.04 for
  both); 30 steps late keeps 0.51 (predicted at most 0.3; failed).
\end{itemize}

\subsection{Interventions at width
2048}\label{interventions-at-width-2048}

\emph{Table C4. Width 2048: endpoint changes relative to the
retained-state branch (three-seed means), and switch specificity per
seed. Negative values are improvements.}

{\def\LTcaptype{none} 
\begin{longtable}[]{@{}lll@{}}
\toprule\noalign{}
Intervention & Web loss change & Code loss change \\
\midrule\noalign{}
\endhead
\bottomrule\noalign{}
\endlastfoot
Clear Muon's matrix momentum & $-$0.1273 & $-$0.0028 \\
Full optimizer reset & +0.0339 & +0.0041 \\
30-step learning-rate rewarm & $-$0.0873 & +0.0067 \\
Replay 3/64 plus clearing & $-$0.2889 & +0.0048 \\
\end{longtable}
}

{\def\LTcaptype{none} 
\begin{longtable}[]{@{}
  >{\raggedright\arraybackslash}p{(\linewidth - 10\tabcolsep) * \real{0.1667}}
  >{\raggedright\arraybackslash}p{(\linewidth - 10\tabcolsep) * \real{0.1667}}
  >{\raggedright\arraybackslash}p{(\linewidth - 10\tabcolsep) * \real{0.1667}}
  >{\raggedright\arraybackslash}p{(\linewidth - 10\tabcolsep) * \real{0.1667}}
  >{\raggedright\arraybackslash}p{(\linewidth - 10\tabcolsep) * \real{0.1667}}
  >{\raggedright\arraybackslash}p{(\linewidth - 10\tabcolsep) * \real{0.1667}}@{}}
\toprule\noalign{}
\begin{minipage}[b]{\linewidth}\raggedright
Seed
\end{minipage} & \begin{minipage}[b]{\linewidth}\raggedright
Muon gain, continued web
\end{minipage} & \begin{minipage}[b]{\linewidth}\raggedright
Muon gain increase from switching
\end{minipage} & \begin{minipage}[b]{\linewidth}\raggedright
AdamW gain, continued web
\end{minipage} & \begin{minipage}[b]{\linewidth}\raggedright
AdamW gain increase from switching
\end{minipage} & \begin{minipage}[b]{\linewidth}\raggedright
Interaction
\end{minipage} \\
\midrule\noalign{}
\endhead
\bottomrule\noalign{}
\endlastfoot
1337\textdagger{} & 0.0012 & 0.1291 & 0.0011 & 0.0383 & 0.0908 \\
2027 & 0.00120 & 0.12558 & 0.00090 & 0.04791 & 0.07767 \\
4242 & 0.00127 & 0.12370 & 0.00103 & 0.04576 & 0.07794 \\
\end{longtable}
}

\textbf{Rare-token gradient spikes.} Python tokens that never occur in
the web data have input-embedding rows near zero at the switch. In seeds
2027 and 4242 the retained-state replays each show one extreme gradient
after two updates (pre-clipping norms 198,447 and 29,171). A registered
repair rescales every input row used in the Python stream with boundary
RMS in \((0,10^{-6})\) to RMS 0.1, keeping row directions, output
embeddings and optimizer state. All repaired trajectories have maximum
norm at most 11.67. Clearing after repair improves endpoint web loss by
0.12493 and 0.12471 (98.5\% and 99.8\% of the original gain) and code
loss by 0.00399 and 0.00361, meeting the registered thresholds.

\subsection{Targets, mixtures and anneal
length}\label{targets-mixtures-and-anneal-length}

\emph{Table C5. Clearing benefit under other targets, mixtures and
budgets (width 2048 unless stated).}

{\def\LTcaptype{none} 
\begin{longtable}[]{@{}
  >{\raggedright\arraybackslash}p{(\linewidth - 6\tabcolsep) * \real{0.2500}}
  >{\raggedright\arraybackslash}p{(\linewidth - 6\tabcolsep) * \real{0.2500}}
  >{\raggedright\arraybackslash}p{(\linewidth - 6\tabcolsep) * \real{0.2500}}
  >{\raggedright\arraybackslash}p{(\linewidth - 6\tabcolsep) * \real{0.2500}}@{}}
\toprule\noalign{}
\begin{minipage}[b]{\linewidth}\raggedright
Condition
\end{minipage} & \begin{minipage}[b]{\linewidth}\raggedright
Seeds
\end{minipage} & \begin{minipage}[b]{\linewidth}\raggedright
Old-domain benefit
\end{minipage} & \begin{minipage}[b]{\linewidth}\raggedright
New-domain change
\end{minipage} \\
\midrule\noalign{}
\endhead
\bottomrule\noalign{}
\endlastfoot
Retain 16/64 web sequences (R) & 1337, 2027, 4242 & 0.0091, 0.0086,
0.0082 & $-$0.0026, $-$0.0027, $-$0.0020 \\
Reverse switch, code $\to$ web & 3 seeds $\times$ 2 optimizers & code benefit
0.0426--0.0565 (Muon), 0.0369--0.0395 (AdamW) & web $-$0.0036 to
+0.0008 \\
WikiText-103 target, pure / 25\% web (R: transfer) & 2027 / 4242 &
0.0048 / 0.0022; 0.0159 / 0.0022 & improved in all four; passed in one
of two seeds \\
1,000-update anneal, pure code & 1337, 2027 & 0.0582, 0.0549 & -- \\
3,000-update anneal, pure code / 25\% web & 1337 & 0.0309 / 0.0006 &
-- \\
Synthetic arithmetic target (Muon) & 1337 & web loss 5.0928 retained
vs.~3.7628 cleared (benefit 1.3300) & sequence loss 2.1432 vs.~2.1346;
answer NLL 3.0869 vs.~3.0420; exact answers 25/4,096 in both \\
Held-out WikiText-103, pure-Python endpoints & 1337 & NLL 4.16745
cleared, 4.20935 input half-dose, 4.31383 retained & -- \\
\end{longtable}
}

Notes: the arithmetic criterion (benefit above 0.0301 with arithmetic
cost at most 0.01) was registered before training; the replayed
arithmetic endpoints matched the original runs within 0.0173 (web) and
0.00282 (arithmetic). WikiText overlap with the pretraining corpus has
not been ruled out.

\textbf{Single-update length and direction exchange.} At the discovery
checkpoint we built the retained-state and cleared-state hidden updates
for one target batch and exchanged their global lengths while keeping
their directions. On two arithmetic batches, shortening the
retained-state update recovered 72\% and 66\% of the single-step
web-loss disadvantage, and lengthening the cleared-state update restored
92\% and 108\% (registered length criterion met). On two code batches
the same exchanges recovered 42\% and 31\%, and lengthening the cleared
update added $-$3\% and 9\%, so on code the one-step damage comes mostly
from direction.

\subsection{Negative results}\label{negative-results}

\emph{Table C6. Registered predictions that failed or were only partly
supported.}

{\def\LTcaptype{none} 
\begin{longtable}[]{@{}
  >{\raggedright\arraybackslash}p{(\linewidth - 4\tabcolsep) * \real{0.3333}}
  >{\raggedright\arraybackslash}p{(\linewidth - 4\tabcolsep) * \real{0.3333}}
  >{\raggedright\arraybackslash}p{(\linewidth - 4\tabcolsep) * \real{0.3333}}@{}}
\toprule\noalign{}
\begin{minipage}[b]{\linewidth}\raggedright
Test
\end{minipage} & \begin{minipage}[b]{\linewidth}\raggedright
Prediction
\end{minipage} & \begin{minipage}[b]{\linewidth}\raggedright
Outcome
\end{minipage} \\
\midrule\noalign{}
\endhead
\bottomrule\noalign{}
\endlastfoot
Batch composition & grouping similar code sequences raises the clearing
benefit by at least 0.01 & gradient consistency 0.32 $\to$ 0.91, but benefit
0.130 grouped vs.~0.118 mixed ($-$0.012; one seed) \\
Momentum time scale & peak position and height scale with
\(1/(1-\beta)\) & $\beta$ = 0.9 / 0.95 / 0.98 moved the peak to 20 / 40 / 50
steps and its height to 0.381 / 0.306 / 0.261; both predictions
failed \\
Short-window forecast & growth of the benefit between updates 10 and 30
separates high from low benefit & all four conditions low
(0.00337--0.00492); no discrimination; clearing also improved target
loss by 0.00272--0.00459 \\
Depth (24 layers, width 1024) & equal-progress excess as at width 2048 &
50-step excess 0.1888 / 0.1684, but equal-progress excess $-$0.0117 /
$-$0.1825 at code loss 1.8 \\
Small independent implementation (4 layers, width 512, native Muon) &
endpoint interaction at least 0.020 & 0.01555 / 0.01167 (benefit at
update 30: 0.06277 / 0.06630; endpoint 0.01662 / 0.01149) \\
Automatic trigger (gradient--momentum cosine) & match a known-boundary
clear & fired 2 steps after the first switch, but also falsely at step
3,925 (all seeds) and missed the second switch in two seeds \\
Early vs.~late dose schedule & late arm worse by at least 0.01 & $-$0.0121
to $-$0.0104; rescaled follow-up +0.00979 / +0.00743 \\
Terminal path linearity & half-dose displacement within 0.20 of half the
full displacement & deviation 0.973 \\
Sign map (Table C7) & half dose leaves at least 0.5 and more than Muon;
formula error at most 0.10 and below baselines & 0.40--0.46; formula
error up to 0.138; \(P=a\) more accurate \\
Loss-based CUSUM trigger with retroactive subtraction (SmolLM2-360M,
four streams; threshold frozen on two continuation streams) & no alarm
on continuation streams; alarm within 10 updates; recovers at least 0.80
of clearing; code cost at most 0.010; all in 4/4 streams & no false
alarms, but alarms at updates 6, 9, 14, 18; recovery 0.94, 0.93, 0.87,
0.76; failed (2/4) \\
Gradual drift, output dose following the mixture share (prediction,
descriptive) & no worse than the best single clear & gain 0.0007--0.0012
against 0.010--0.016 for clearing at the end of the ramp; failed in 4/4
streams \\
\end{longtable}
}

\emph{Table C7. Cross-optimizer test with the sign map (width 512,
learning-rate multiplier 0.5 after a registered stability check).
Fractions of the damage left at doses 0.25 / 0.5 / 0.75.}

{\def\LTcaptype{none} 
\begin{longtable}[]{@{}
  >{\raggedright\arraybackslash}p{(\linewidth - 6\tabcolsep) * \real{0.2500}}
  >{\raggedright\arraybackslash}p{(\linewidth - 6\tabcolsep) * \real{0.2500}}
  >{\raggedright\arraybackslash}p{(\linewidth - 6\tabcolsep) * \real{0.2500}}
  >{\raggedright\arraybackslash}p{(\linewidth - 6\tabcolsep) * \real{0.2500}}@{}}
\toprule\noalign{}
\begin{minipage}[b]{\linewidth}\raggedright
Seed
\end{minipage} & \begin{minipage}[b]{\linewidth}\raggedright
I50(0) / I50(1)
\end{minipage} & \begin{minipage}[b]{\linewidth}\raggedright
Measured
\end{minipage} & \begin{minipage}[b]{\linewidth}\raggedright
Formula (recorded before the branches)
\end{minipage} \\
\midrule\noalign{}
\endhead
\bottomrule\noalign{}
\endlastfoot
1337 & 0.3205 / 0.5334 & 0.153 / 0.400 / 0.727 & 0.291 / 0.555 /
0.790 \\
2027 & 0.3319 / 0.5359 & 0.207 / 0.456 / 0.739 & 0.295 / 0.559 /
0.792 \\
4242 & 0.3316 / 0.5088 & 0.187 / 0.426 / 0.651 & 0.282 / 0.544 /
0.783 \\
\end{longtable}
}

The sign map returns \(\mathrm{sign}(G)/\sqrt{\max(m,n)}\), so every
element moves by \(0.2\,\mathrm{lr}\); momentum, dose placement, data
and seeds match the width-512 Muon runs. Mean errors: formula 0.105,
\(a^{0.792}\) 0.131, \(a^2\) 0.147, NS0 0.122, \(P=a\) 0.062.

\emph{Table C8. Switch detection and gradual drift on SmolLM2-360M
(300-update cosine anneal; web gain = ClimbMix NLL of the retained
branch minus the arm's; code cost = arm minus retained Python NLL).
Drift: Python share rises linearly from 0/32 to 32/32 rows over updates
1--100. GC0/GC50/GC100 clear at update 0/50/100; GA is the frozen
detector; GO scales the history by one minus the Python share. F150: one
forced clear at update 150 of an unchanged continuation stream.}

{\def\LTcaptype{none} 
\begin{longtable}[]{@{}
  >{\raggedright\arraybackslash}p{(\linewidth - 16\tabcolsep) * \real{0.1111}}
  >{\raggedright\arraybackslash}p{(\linewidth - 16\tabcolsep) * \real{0.1111}}
  >{\raggedright\arraybackslash}p{(\linewidth - 16\tabcolsep) * \real{0.1111}}
  >{\raggedright\arraybackslash}p{(\linewidth - 16\tabcolsep) * \real{0.1111}}
  >{\raggedright\arraybackslash}p{(\linewidth - 16\tabcolsep) * \real{0.1111}}
  >{\raggedright\arraybackslash}p{(\linewidth - 16\tabcolsep) * \real{0.1111}}
  >{\raggedright\arraybackslash}p{(\linewidth - 16\tabcolsep) * \real{0.1111}}
  >{\raggedright\arraybackslash}p{(\linewidth - 16\tabcolsep) * \real{0.1111}}
  >{\raggedright\arraybackslash}p{(\linewidth - 16\tabcolsep) * \real{0.1111}}@{}}
\toprule\noalign{}
\begin{minipage}[b]{\linewidth}\raggedright
Stream
\end{minipage} & \begin{minipage}[b]{\linewidth}\raggedright
Detector alarm (hard switch)
\end{minipage} & \begin{minipage}[b]{\linewidth}\raggedright
Recovery
\end{minipage} & \begin{minipage}[b]{\linewidth}\raggedright
GC0
\end{minipage} & \begin{minipage}[b]{\linewidth}\raggedright
GC50
\end{minipage} & \begin{minipage}[b]{\linewidth}\raggedright
GC100
\end{minipage} & \begin{minipage}[b]{\linewidth}\raggedright
GA (alarm)
\end{minipage} & \begin{minipage}[b]{\linewidth}\raggedright
GO
\end{minipage} & \begin{minipage}[b]{\linewidth}\raggedright
F150 web / code
\end{minipage} \\
\midrule\noalign{}
\endhead
\bottomrule\noalign{}
\endlastfoot
8128 & update 6 & 0.94 & 0.0014 & 0.0012 & 0.0160 & 0.0018 (54) & 0.0007
& $-$0.0001 / $-$0.0016 \\
9967 & update 9 & 0.93 & 0.0021 & 0.0050 & 0.0106 & 0.0010 (59) & 0.0009
& +0.0003 / +0.0000 \\
20261129 & update 14 & 0.87 & 0.0019 & 0.0041 & 0.0097 & 0.0039 (70) &
0.0009 & +0.0004 / $-$0.0003 \\
20261130 & update 18 & 0.76 & 0.0016 & 0.0022 & 0.0136 & 0.0010 (58) &
0.0012 & +0.0002 / $-$0.0004 \\
\end{longtable}
}

Every drift arm lowers Python NLL slightly (by 0.0000--0.0013). Clearing
at the end of the ramp discards a buffer that already contains
mixed-stage gradients. The detector never fired on the continuation
streams (registered false-alarm test passed, 4/4).

\emph{Table C9. Low-dose follow-up at width 512 (frozen 11/30). P: the
formula's prediction recorded before the blind test; Y: damage left by a
constant output dose \(\lambda=\sqrt{P}\); X: damage left by the
original input dose. \(X-P=(Y-P)+(X-Y)\) is an accounting split under
this comparator, not a mediation result. Last two columns: after
clearing, replacing NS5 by norm-matched NS0 for 50 updates, increase in
the 50-step web-loss rise and in Python loss.}

{\def\LTcaptype{none} 
\begin{longtable}[]{@{}
  >{\raggedright\arraybackslash}p{(\linewidth - 14\tabcolsep) * \real{0.1250}}
  >{\raggedright\arraybackslash}p{(\linewidth - 14\tabcolsep) * \real{0.1250}}
  >{\raggedright\arraybackslash}p{(\linewidth - 14\tabcolsep) * \real{0.1250}}
  >{\raggedright\arraybackslash}p{(\linewidth - 14\tabcolsep) * \real{0.1250}}
  >{\raggedright\arraybackslash}p{(\linewidth - 14\tabcolsep) * \real{0.1250}}
  >{\raggedright\arraybackslash}p{(\linewidth - 14\tabcolsep) * \real{0.1250}}
  >{\raggedright\arraybackslash}p{(\linewidth - 14\tabcolsep) * \real{0.1250}}
  >{\raggedright\arraybackslash}p{(\linewidth - 14\tabcolsep) * \real{0.1250}}@{}}
\toprule\noalign{}
\begin{minipage}[b]{\linewidth}\raggedright
Seed
\end{minipage} & \begin{minipage}[b]{\linewidth}\raggedright
P at \(a\) = 0.1 / 0.9
\end{minipage} & \begin{minipage}[b]{\linewidth}\raggedright
Y
\end{minipage} & \begin{minipage}[b]{\linewidth}\raggedright
X
\end{minipage} & \begin{minipage}[b]{\linewidth}\raggedright
Y $-$ P
\end{minipage} & \begin{minipage}[b]{\linewidth}\raggedright
X $-$ Y
\end{minipage} & \begin{minipage}[b]{\linewidth}\raggedright
NS0 after clear: web
\end{minipage} & \begin{minipage}[b]{\linewidth}\raggedright
code
\end{minipage} \\
\midrule\noalign{}
\endhead
\bottomrule\noalign{}
\endlastfoot
1337 & 0.075 / 0.925 & 0.091 / 0.930 & 0.126 / 0.926 & +0.016 / +0.005 &
+0.035 / $-$0.004 & 0.594 & 0.478 \\
2027 & 0.079 / 0.928 & 0.103 / 0.938 & 0.141 / 0.930 & +0.024 / +0.010 &
+0.038 / $-$0.008 & 0.612 & 0.414 \\
4242 & 0.079 / 0.925 & 0.122 / 0.945 & 0.144 / 0.933 & +0.042 / +0.019 &
+0.022 / $-$0.012 & 0.618 & 0.431 \\
\end{longtable}
}

\subsection{Public checkpoints: configuration and per-stream
results}\label{public-checkpoints-configuration-and-per-stream-results}

\emph{Table C10. Configuration of the public-checkpoint experiments
(SmolLM2 and OLMo-2).}

{\def\LTcaptype{none} 
\begin{longtable}[]{@{}
  >{\raggedright\arraybackslash}p{(\linewidth - 2\tabcolsep) * \real{0.5000}}
  >{\raggedright\arraybackslash}p{(\linewidth - 2\tabcolsep) * \real{0.5000}}@{}}
\toprule\noalign{}
\begin{minipage}[b]{\linewidth}\raggedright
Item
\end{minipage} & \begin{minipage}[b]{\linewidth}\raggedright
Setting
\end{minipage} \\
\midrule\noalign{}
\endhead
\bottomrule\noalign{}
\endlastfoot
Models & SmolLM2-360M Base (revision \texttt{f8027fd0eaea…}),
SmolLM2-1.7B Base (revision \texttt{effd688a12921b4c…}), OLMo-2-1124-7B
(revision \texttt{7df9a82518af…}) \\
Software & Transformers 4.57.3 (Llama SDPA), PyTorch 2.14.1+cu126, FP32
parameters, BF16 autocast \\
Muon & native PyTorch Muon on all hidden matrices (224 at 360M, 168 at
1.7B, 224 at 7B); momentum 0.95, Nesterov, 5 iterations,
\texttt{match\_rms\_adamw}, learning rate 0.0003 (7B: 0.000075), decay
0.1 \\
Other parameters & AdamW, learning rate 0.0001 (7B: 0.000025), decay
0.1, default betas; gradient-norm cap 1.0 \\
Batch & 1,024-token context, 32 sequences per update, microbatch 4 (7B:
microbatch 1 with activation checkpointing; optimizer states in pinned
CPU memory) \\
Schedule & 500 adaptation updates (20-step warmup, then constant);
300-update branches with cosine decay to 0.1$\times$ \\
Data & streams 8128, 9967, 20261129, 20261130: ClimbMix shards
00060--00063 and CodeParrot files 1--4; validation 131,072 tokens each
from ClimbMix 06542 and CodeParrot 54 \\
Registration & first two streams: original protocol; method arms: a
separate protocol frozen before any arm ran; the two later streams added
before any of their training; 1.7B registered before the weights were
downloaded; time-stamped registrations will be released with the code
and logs \\
Checks & shared weights and paired token streams verified by SHA-256
(Table C15); output-dose replays matched native baselines within
0.000241 \\
\end{longtable}
}

\emph{Table C11. SmolLM2-360M per-stream results for the registered
tests on the first two streams (ClimbMix benefit; Python change in
parentheses).}

{\def\LTcaptype{none} 
\begin{longtable}[]{@{}
  >{\raggedright\arraybackslash}p{(\linewidth - 4\tabcolsep) * \real{0.3333}}
  >{\raggedright\arraybackslash}p{(\linewidth - 4\tabcolsep) * \real{0.3333}}
  >{\raggedright\arraybackslash}p{(\linewidth - 4\tabcolsep) * \real{0.3333}}@{}}
\toprule\noalign{}
\begin{minipage}[b]{\linewidth}\raggedright
Test
\end{minipage} & \begin{minipage}[b]{\linewidth}\raggedright
Stream 8128
\end{minipage} & \begin{minipage}[b]{\linewidth}\raggedright
Stream 9967
\end{minipage} \\
\midrule\noalign{}
\endhead
\bottomrule\noalign{}
\endlastfoot
Reset benefit after switching & 0.03868 ($-$0.00040) & 0.04161
($-$0.00060) \\
Reset benefit when continuing & 0.00048 & 0.00075 \\
Switch-by-reset interaction & 0.03820 & 0.04087 \\
Reset benefit, 1,000-update anneal & 0.02745 ($-$0.00013) & 0.02772
($-$0.00025) \\
Replay 3/64 alone & 0.0567 & 0.0555 \\
Reset added under 3/64 replay & 0.00656 ($-$0.00031) & 0.00756
($-$0.00037) \\
Input / output half-dose, fraction left & 0.512 / 0.282 & 0.512 /
0.278 \\
Removing the pre-switch component after 10 updates, fraction kept &
0.911 & 0.915 \\
\end{longtable}
}

The two later streams pass the reset criterion with benefits 0.0362 and
0.0520 (interactions 0.0352 and 0.0512; Python $-$0.0002 and $-$0.0003).

\emph{Table C12. Zero-shot evaluation of the Python endpoints after the
anneal (reset minus retain; SmolLM2-360M and OLMo-2-7B, same tasks and
code). Accuracy differences with paired item-bootstrap 95\% intervals
(4,000 resamples); for HumanEval, the change in teacher-forced NLL of
the reference solutions (problem bootstrap of the token-weighted mean).
The 360M rows are not part of a registered decision; the 7B evaluation
was registered, as descriptive, before it ran.}

{\def\LTcaptype{none} 
\begin{longtable}[]{@{}
  >{\raggedright\arraybackslash}p{(\linewidth - 4\tabcolsep) * \real{0.3333}}
  >{\raggedright\arraybackslash}p{(\linewidth - 4\tabcolsep) * \real{0.3333}}
  >{\raggedright\arraybackslash}p{(\linewidth - 4\tabcolsep) * \real{0.3333}}@{}}
\toprule\noalign{}
\begin{minipage}[b]{\linewidth}\raggedright
Model, task
\end{minipage} & \begin{minipage}[b]{\linewidth}\raggedright
Stream 8128
\end{minipage} & \begin{minipage}[b]{\linewidth}\raggedright
Stream 9967
\end{minipage} \\
\midrule\noalign{}
\endhead
\bottomrule\noalign{}
\endlastfoot
360M, HellaSwag & +0.0015 {[}$-$0.0022, +0.0052{]} & +0.0044 {[}+0.0008,
+0.0081{]} \\
360M, ARC-Easy & +0.0088 {[}+0.0013, +0.0164{]} & +0.0042 {[}$-$0.0042,
+0.0126{]} \\
360M, PIQA & $-$0.0044 {[}$-$0.0114, +0.0022{]} & +0.0087 {[}+0.0000,
+0.0174{]} \\
360M, LAMBADA & +0.0435 {[}+0.0365, +0.0507{]} & +0.0023 {[}$-$0.0035,
+0.0082{]} \\
360M, HumanEval reference NLL & +0.0015 {[}+0.0008, +0.0023{]} & +0.0005
{[}$-$0.0004, +0.0013{]} \\
OLMo-2-7B, HellaSwag & +0.0063 {[}+0.0021, +0.0106{]} & +0.0152
{[}+0.0110, +0.0194{]} \\
OLMo-2-7B, ARC-Easy & $-$0.0025 {[}$-$0.0118, +0.0063{]} & +0.0434
{[}+0.0320, +0.0547{]} \\
OLMo-2-7B, PIQA & +0.0011 {[}$-$0.0087, +0.0114{]} & +0.0098 {[}+0.0011,
+0.0190{]} \\
OLMo-2-7B, LAMBADA & +0.0016 {[}$-$0.0054, +0.0083{]} & +0.0194
{[}+0.0124, +0.0260{]} \\
OLMo-2-7B, HumanEval reference NLL & $-$0.0031 {[}$-$0.0060, $-$0.0001{]} &
+0.0016 {[}$-$0.0002, +0.0035{]} \\
\end{longtable}
}

\emph{Table C13. Paired bootstrap over evaluation sequences for the four
360M streams (128 sequences of 1,024 tokens per corpus; blocks of eight
adjacent sequences; 10,000 resamples). Re-evaluated BF16 endpoints match
the stored NLLs within 0.00033.}

{\def\LTcaptype{none} 
\begin{longtable}[]{@{}
  >{\raggedright\arraybackslash}p{(\linewidth - 6\tabcolsep) * \real{0.2500}}
  >{\raggedright\arraybackslash}p{(\linewidth - 6\tabcolsep) * \real{0.2500}}
  >{\raggedright\arraybackslash}p{(\linewidth - 6\tabcolsep) * \real{0.2500}}
  >{\raggedright\arraybackslash}p{(\linewidth - 6\tabcolsep) * \real{0.2500}}@{}}
\toprule\noalign{}
\begin{minipage}[b]{\linewidth}\raggedright
Stream
\end{minipage} & \begin{minipage}[b]{\linewidth}\raggedright
Benefit after switch, 95\% interval
\end{minipage} & \begin{minipage}[b]{\linewidth}\raggedright
Interaction, 95\% interval
\end{minipage} & \begin{minipage}[b]{\linewidth}\raggedright
Sequences favoring reset
\end{minipage} \\
\midrule\noalign{}
\endhead
\bottomrule\noalign{}
\endlastfoot
8128 & {[}0.0360, 0.0415{]} & {[}0.0353, 0.0409{]} & 100\% \\
9967 & {[}0.0368, 0.0460{]} & {[}0.0362, 0.0453{]} & 98\% \\
20261129 & {[}0.0321, 0.0406{]} & {[}0.0308, 0.0397{]} & 98\% \\
20261130 & {[}0.0460, 0.0577{]} & {[}0.0453, 0.0566{]} & 100\% \\
\end{longtable}
}

Python-cost intervals lie within {[}$-$0.0007, +0.0002{]}. The
within-stream standard errors of the interaction (0.0014--0.0030) are
smaller than its standard deviation across streams (0.0068). The method
arms and the width-2048 branches kept no endpoint weights, so their
uncertainty is the spread across streams or seeds.

\emph{Table C14. SmolLM2 endpoint NLL (ClimbMix / Python) after the
300-update anneal, for every arm and stream. The 1.7B adaptation starts
from ClimbMix NLL 2.1485.}

{\def\LTcaptype{none} 
\begin{longtable}[]{@{}
  >{\raggedright\arraybackslash}p{(\linewidth - 12\tabcolsep) * \real{0.1429}}
  >{\raggedright\arraybackslash}p{(\linewidth - 12\tabcolsep) * \real{0.1429}}
  >{\raggedright\arraybackslash}p{(\linewidth - 12\tabcolsep) * \real{0.1429}}
  >{\raggedright\arraybackslash}p{(\linewidth - 12\tabcolsep) * \real{0.1429}}
  >{\raggedright\arraybackslash}p{(\linewidth - 12\tabcolsep) * \real{0.1429}}
  >{\raggedright\arraybackslash}p{(\linewidth - 12\tabcolsep) * \real{0.1429}}
  >{\raggedright\arraybackslash}p{(\linewidth - 12\tabcolsep) * \real{0.1429}}@{}}
\toprule\noalign{}
\begin{minipage}[b]{\linewidth}\raggedright
Arm
\end{minipage} & \begin{minipage}[b]{\linewidth}\raggedright
360M, 8128
\end{minipage} & \begin{minipage}[b]{\linewidth}\raggedright
360M, 9967
\end{minipage} & \begin{minipage}[b]{\linewidth}\raggedright
360M, 20261129
\end{minipage} & \begin{minipage}[b]{\linewidth}\raggedright
360M, 20261130
\end{minipage} & \begin{minipage}[b]{\linewidth}\raggedright
1.7B, 8128
\end{minipage} & \begin{minipage}[b]{\linewidth}\raggedright
1.7B, 9967
\end{minipage} \\
\midrule\noalign{}
\endhead
\bottomrule\noalign{}
\endlastfoot
Retain all state & 2.4534 / 1.3221 & 2.4534 / 1.3088 & 2.4485 / 1.3091 &
2.4656 / 1.3218 & 2.3490 / 1.1899 & 2.3489 / 1.1728 \\
Clear Muon momentum & 2.4147 / 1.3217 & 2.4118 / 1.3082 & 2.4124 /
1.3089 & 2.4136 / 1.3214 & 2.2512 / 1.1896 & 2.2511 / 1.1718 \\
Full optimizer reset & 2.4255 / 1.3218 & 2.4237 / 1.3089 & 2.4241 /
1.3098 & 2.4245 / 1.3221 & -- & -- \\
30-update rewarm & 2.4358 / 1.3224 & 2.4339 / 1.3090 & 2.4325 / 1.3086 &
2.4466 / 1.3226 & -- & -- \\
Rewarm + clear & 2.4194 / 1.3222 & 2.4160 / 1.3087 & 2.4167 / 1.3084 &
2.4201 / 1.3223 & -- & -- \\
Zero 10 updates late & 2.4090 / 1.3215 & 2.4072 / 1.3078 & 2.4091 /
1.3083 & 2.4117 / 1.3213 & -- & -- \\
Zero 30 updates late & 2.4221 / 1.3211 & 2.4219 / 1.3079 & 2.4214 /
1.3081 & 2.4293 / 1.3212 & -- & -- \\
Subtract pre-switch part, 30 late & 2.4316 / 1.3219 & 2.4299 / 1.3085 &
2.4278 / 1.3091 & 2.4373 / 1.3216 & -- & -- \\
Subtract pre-switch part, 50 late & 2.4431 / 1.3220 & 2.4431 / 1.3087 &
2.4393 / 1.3091 & 2.4527 / 1.3216 & -- & -- \\
Replay 8/32 & 2.3793 / 1.3238 & 2.3809 / 1.3241 & 2.3808 / 1.3228 &
2.3809 / 1.3258 & -- & -- \\
Replay 8/32 + clear & 2.3773 / 1.3237 & 2.3786 / 1.3237 & 2.3787 /
1.3228 & 2.3787 / 1.3255 & -- & -- \\
Input half-dose & -- & -- & -- & -- & 2.3006 / 1.1898 & 2.3048 /
1.1723 \\
Output half-dose & -- & -- & -- & -- & 2.2753 / 1.1897 & 2.2806 /
1.1725 \\
Continued ClimbMix, retain / clear & 2.3632 / 2.3627 & 2.3630 / 2.3622 &
2.3627 / 2.3618 & 2.3652 / 2.3645 & 2.1808 / 2.1778 & 2.1798 / 2.1771 \\
\end{longtable}
}

\emph{Table C15. SHA-256 prefixes of the boundary model and Muon state,
and of the adaptation, switched (Python) and continued (ClimbMix)
training token streams, SmolLM2-360M.}

{\def\LTcaptype{none} 
\begin{longtable}[]{@{}
  >{\raggedright\arraybackslash}p{(\linewidth - 10\tabcolsep) * \real{0.1667}}
  >{\raggedright\arraybackslash}p{(\linewidth - 10\tabcolsep) * \real{0.1667}}
  >{\raggedright\arraybackslash}p{(\linewidth - 10\tabcolsep) * \real{0.1667}}
  >{\raggedright\arraybackslash}p{(\linewidth - 10\tabcolsep) * \real{0.1667}}
  >{\raggedright\arraybackslash}p{(\linewidth - 10\tabcolsep) * \real{0.1667}}
  >{\raggedright\arraybackslash}p{(\linewidth - 10\tabcolsep) * \real{0.1667}}@{}}
\toprule\noalign{}
\begin{minipage}[b]{\linewidth}\raggedright
Stream
\end{minipage} & \begin{minipage}[b]{\linewidth}\raggedright
Model
\end{minipage} & \begin{minipage}[b]{\linewidth}\raggedright
Muon state
\end{minipage} & \begin{minipage}[b]{\linewidth}\raggedright
Adaptation tokens
\end{minipage} & \begin{minipage}[b]{\linewidth}\raggedright
Python tokens
\end{minipage} & \begin{minipage}[b]{\linewidth}\raggedright
Continued tokens
\end{minipage} \\
\midrule\noalign{}
\endhead
\bottomrule\noalign{}
\endlastfoot
8128 & \texttt{c85279140d6f} & \texttt{3052eae8f4ec} &
\texttt{c439875cd75a} & \texttt{402974841024} & \texttt{5602c265489b} \\
9967 & \texttt{051fea4854b0} & \texttt{6c176c2cef2b} &
\texttt{3c2f3811cd0f} & \texttt{c2eda0669342} & \texttt{11afb5a5f95c} \\
20261129 & \texttt{d45c29797d25} & \texttt{0787ab9dfee4} &
\texttt{a4f5412e3d00} & \texttt{a28f49c472b2} & \texttt{219f76d41905} \\
20261130 & \texttt{87d344e76a74} & \texttt{e2fa8620802a} &
\texttt{d6621b0e0832} & \texttt{90f46946e08e} & \texttt{b64ed94f4397} \\
\end{longtable}
}

For 1.7B the tokenizer files are identical, so streams 8128 and 9967
reuse the packed 360M tokens. A launcher error first skipped the smoke
run of stream 9967, which the pipeline requires; that stream was
restarted with its smoke run and nothing else changed.

\textbf{OLMo-2-7B.} The protocol was registered before the weights were
downloaded and is the SmolLM2 protocol with three changes. (i) Tokens
are re-packed with the OLMo-2 tokenizer from the same ClimbMix shards
and CodeParrot files. (ii) The fp32 weights, gradients and optimizer
states of a 7B model do not fit on one 80 GB GPU, so the Muon momentum
and the AdamW states live in pinned CPU memory and are moved to the GPU
for each update, with the same arithmetic as native PyTorch Muon. Before
any 7B training we ran this implementation and native Muon for 15
updates on SmolLM2-1.7B in deterministic mode; every training loss and
the final validation loss were identical (difference exactly 0).
(Without deterministic kernels, two native runs already differ by up to
\(4.9\times10^{-4}\), which is why the registered gate was amended to
deterministic mode before it was run.) (iii) Microbatch 1 with
activation checkpointing; each update still averages over 32 sequences.

\emph{The first run was unstable.} With the registered learning rates
(Muon 0.0003, AdamW 0.0001), the 500-update adaptation on ClimbMix
itself damaged the model: ClimbMix loss rose from 2.161 to 2.732 and
Python loss from 1.362 to 2.993, against +0.07 for SmolLM2-1.7B. Its
nominal reset benefit (0.366; interaction 0.356) was measured on a
damaged model and is not counted as a replication. Before any new run we
registered a rule that uses only pre-switch data: train 100 adaptation
updates on stream 8128 with both learning rates multiplied by \(s\), and
accept the first \(s\in\{1/4, 1/8\}\) for which the ClimbMix loss at
update 100 is at most 0.05 above its initial value. With \(s=1/4\) the
loss went 2.1613, 2.1323, 2.1619 at updates 0, 50, 100 (+0.0006), so
\(s=1/4\) was used for both streams and all six arms, with criteria
unchanged.

\emph{Table C16. OLMo-2-7B per-stream results (learning rates $\times$ 1/4).
ClimbMix / Python NLL; both streams start from 2.161 / 1.362.}

{\def\LTcaptype{none} 
\begin{longtable}[]{@{}
  >{\raggedright\arraybackslash}p{(\linewidth - 4\tabcolsep) * \real{0.3333}}
  >{\raggedright\arraybackslash}p{(\linewidth - 4\tabcolsep) * \real{0.3333}}
  >{\raggedright\arraybackslash}p{(\linewidth - 4\tabcolsep) * \real{0.3333}}@{}}
\toprule\noalign{}
\begin{minipage}[b]{\linewidth}\raggedright
\end{minipage} & \begin{minipage}[b]{\linewidth}\raggedright
Stream 8128
\end{minipage} & \begin{minipage}[b]{\linewidth}\raggedright
Stream 9967
\end{minipage} \\
\midrule\noalign{}
\endhead
\bottomrule\noalign{}
\endlastfoot
After 500 adaptation updates (the switch) & 2.2131 / 1.5348 & 2.2114 /
1.5200 \\
Switch to Python, retain & 2.3490 / 1.3970 & 2.3309 / 1.3212 \\
Switch to Python, clear & 2.2458 / 1.3960 & 2.2453 / 1.3218 \\
Switch, input half-dose & 2.3010 / 1.3967 & 2.2927 / 1.3213 \\
Switch, output half-dose & 2.2722 / 1.3969 & 2.2689 / 1.3209 \\
Continue ClimbMix, retain / clear & 2.1831 / 2.1794 & 2.1844 / 2.1814 \\
Reset benefit after switch; interaction; code cost (R) & 0.1031; 0.0994;
$-$0.0010 & 0.0856; 0.0825; +0.0005 \\
Damage left by input / output half-dose; gap (R) & 0.535 / 0.256; 0.279
& 0.554 / 0.276; 0.279 \\
\end{longtable}
}

Each 7B update took about 25 seconds, and each stream's six arms about
18 GPU-hours on one A100.

\subsection{Configuration of the main
experiments}\label{configuration-of-the-main-experiments}

\emph{Table C17. Configuration of the from-scratch experiments.}

{\def\LTcaptype{none} 
\begin{longtable}[]{@{}
  >{\raggedright\arraybackslash}p{(\linewidth - 2\tabcolsep) * \real{0.5000}}
  >{\raggedright\arraybackslash}p{(\linewidth - 2\tabcolsep) * \real{0.5000}}@{}}
\toprule\noalign{}
\begin{minipage}[b]{\linewidth}\raggedright
Item
\end{minipage} & \begin{minipage}[b]{\linewidth}\raggedright
Setting
\end{minipage} \\
\midrule\noalign{}
\endhead
\bottomrule\noalign{}
\endlastfoot
Architecture & decoder-only Transformer, RMSNorm pre-normalization,
rotary embeddings, SwiGLU MLP (hidden 8d/3 rounded up to a multiple of
64), head dimension 64, 8 layers, untied embeddings, 1,024-token
context \\
Widths & d $\in$ \{256, 512, 768, 1024, 2048\}: 6M, 26M, 57M, 101M, 405M
non-embedding parameters (610.8M total at d = 2048) \\
Muon & hidden matrices; Nesterov $\beta$ = 0.95; 5 Newton--Schulz iterations,
coefficients (3.4445, $-$4.7750, 2.0315); scale 0.2$\cdot$$\surd$max(m, n) \\
AdamW & embeddings, output layer, normalization gains (and all
parameters in AdamW runs); $\beta$ = (0.9, 0.95), $\varepsilon$ = 10$^{-8}$ \\
Regularization & weight decay 0.1; gradient-norm clip 1.0 \\
Learning rate & $\mu$P with base width 256; 2$^{-9}$ (AdamW sweep over \{2$^{-10}$,
2$^{-9}$, 2$^{-8}$\} at the base width); multiplier 1 for both optimizers (Muon
swept over \{1, 2, 4, 8\}, AdamW over \{0.5, 1, 2\}); embedding init std
0.1, embedding learning-rate multiplier 4 \\
Schedule & 4\% linear warmup, then constant; annealing branches decay
linearly to 0.1$\times$ over 300 updates after the switch \\
Budget & 65,536 tokens per step (64 sequences); d $\leq$ 1024: 400M tokens
(6,104 steps; b1 = 3,052, b2 = 4,578); d = 2048: 3.0B tokens (45,776
steps; b1 = 22,888, b2 = 34,332) \\
Evaluation & 1M held-out tokens per source; every 100 steps (500 at d =
2048) and every 10 steps for 200 steps after each boundary \\
Seeds & width 512: 1337, 2027, 4242; width trend: 1337; width 2048: 1337
(discovery), 2027 and 4242 (validation) \\
\end{longtable}
}

\subsection{Length and direction
interventions}\label{length-and-direction-interventions}

\textbf{Half-dose endpoint decomposition (width 512, 50 updates, frozen
11/30).} For each hidden block on the current branch state, with live
input \(N\) and stale part \(H\), let \(U_j=\Phi_j(N+H)-\Phi_j(N)\),
\(V_j=\Phi_j(N+H/2)-\Phi_j(N)\) and
\(q_j=\lVert V_j\rVert/\lVert U_j\rVert\) for \(j\in\{0,5\}\)
iterations. With \(B\) the native live-only update, the arms are I:
\(B+V_5\) (input half-dose); M5: \(B+q_5U_5\); M0: \(B+q_0U_5\); O:
\(B+U_5/2\) (output half-dose). Each arm computes its rule on its own
trajectory. I and O reproduce the original half-dose arms within 0.0013.

\emph{Table C18. Endpoint decomposition of the input--output half-dose
gap (50-step web-loss rise, nats per token).}

{\def\LTcaptype{none} 
\begin{longtable}[]{@{}
  >{\raggedright\arraybackslash}p{(\linewidth - 10\tabcolsep) * \real{0.1667}}
  >{\raggedright\arraybackslash}p{(\linewidth - 10\tabcolsep) * \real{0.1667}}
  >{\raggedright\arraybackslash}p{(\linewidth - 10\tabcolsep) * \real{0.1667}}
  >{\raggedright\arraybackslash}p{(\linewidth - 10\tabcolsep) * \real{0.1667}}
  >{\raggedright\arraybackslash}p{(\linewidth - 10\tabcolsep) * \real{0.1667}}
  >{\raggedright\arraybackslash}p{(\linewidth - 10\tabcolsep) * \real{0.1667}}@{}}
\toprule\noalign{}
\begin{minipage}[b]{\linewidth}\raggedright
Seed
\end{minipage} & \begin{minipage}[b]{\linewidth}\raggedright
I $-$ O
\end{minipage} & \begin{minipage}[b]{\linewidth}\raggedright
I $-$ M5 (direction)
\end{minipage} & \begin{minipage}[b]{\linewidth}\raggedright
M5 $-$ M0 (length ratio)
\end{minipage} & \begin{minipage}[b]{\linewidth}\raggedright
M0 $-$ O
\end{minipage} & \begin{minipage}[b]{\linewidth}\raggedright
Anchor error
\end{minipage} \\
\midrule\noalign{}
\endhead
\bottomrule\noalign{}
\endlastfoot
1337 & 0.0838 & 0.0261 (31.2\%) & 0.0549 (65.5\%) & 0.0028 (3.3\%) &
0.0009 \\
2027 & 0.0881 & 0.0282 (32.0\%) & 0.0569 (64.6\%) & 0.0030 (3.4\%) &
0.0013 \\
4242 & 0.0827 & 0.0238 (28.8\%) & 0.0560 (67.8\%) & 0.0028 (3.4\%) &
0.0008 \\
\end{longtable}
}

The order of the replacements was registered; another order could split
the gap differently.

\textbf{Full-history decay (frozen 11/30, before any branch).} With
zero-based post-switch update \(t\), the stale part of the Nesterov
input is \(H_t\), starting at \(H^\ast=\beta^2M_0\). Per native block,
\(U_t=\mathrm{NS5}(N_t+H_t)-\mathrm{NS5}(N_t)\) and
\(A=\lVert\mathrm{NS5}(N_0+H^\ast)-\mathrm{NS5}(N_0)\rVert\). All arms
keep the native live update and the direction of \(U_t\) on their own
branch, and agree at \(t=0\); they differ in the length of the stale
response: NS0-decay uses \(A\) times the ratio of the current to the
initial NS0 response norm; geometric from initial length uses
\(A\beta^t\) (what a linear map would give); geometric on native uses
\(\lVert U_t\rVert\beta^t\). A split-keep arm that recomputes the native
update through the same code calibrates the implementation. The primary
estimand (registered) is keep minus NS0-decay in endpoint web loss;
fractions of keep minus clear and of the retained branch's rise are
secondary. No arm hit a zero denominator, skipped an update or produced
a non-finite response. The 1,000-update runs use their own cosine
schedule, so budget and schedule change together; they stopped at the
registered eight-hour budget after two seeds.

\emph{Table C19. Full-history decay arms, endpoint web gain over the
retained branch (fraction of the clearing benefit). Rise: retained
branch's web-loss rise since the switch. Code: NS0-decay arm minus
retained Python loss. Split: split-keep minus native keep.}

{\def\LTcaptype{none} 
\begin{longtable}[]{@{}
  >{\raggedright\arraybackslash}p{(\linewidth - 16\tabcolsep) * \real{0.1111}}
  >{\raggedright\arraybackslash}p{(\linewidth - 16\tabcolsep) * \real{0.1111}}
  >{\raggedright\arraybackslash}p{(\linewidth - 16\tabcolsep) * \real{0.1111}}
  >{\raggedright\arraybackslash}p{(\linewidth - 16\tabcolsep) * \real{0.1111}}
  >{\raggedright\arraybackslash}p{(\linewidth - 16\tabcolsep) * \real{0.1111}}
  >{\raggedright\arraybackslash}p{(\linewidth - 16\tabcolsep) * \real{0.1111}}
  >{\raggedright\arraybackslash}p{(\linewidth - 16\tabcolsep) * \real{0.1111}}
  >{\raggedright\arraybackslash}p{(\linewidth - 16\tabcolsep) * \real{0.1111}}
  >{\raggedright\arraybackslash}p{(\linewidth - 16\tabcolsep) * \real{0.1111}}@{}}
\toprule\noalign{}
\begin{minipage}[b]{\linewidth}\raggedright
Width, updates
\end{minipage} & \begin{minipage}[b]{\linewidth}\raggedright
Seed
\end{minipage} & \begin{minipage}[b]{\linewidth}\raggedright
Rise
\end{minipage} & \begin{minipage}[b]{\linewidth}\raggedright
Clear
\end{minipage} & \begin{minipage}[b]{\linewidth}\raggedright
NS0-decay
\end{minipage} & \begin{minipage}[b]{\linewidth}\raggedright
Geometric from initial length
\end{minipage} & \begin{minipage}[b]{\linewidth}\raggedright
Geometric on native
\end{minipage} & \begin{minipage}[b]{\linewidth}\raggedright
Code
\end{minipage} & \begin{minipage}[b]{\linewidth}\raggedright
Split
\end{minipage} \\
\midrule\noalign{}
\endhead
\bottomrule\noalign{}
\endlastfoot
512, 50 & 1337 & 0.6675 & 0.2763 & 0.1362 (49.3\%) & 0.1458 (52.8\%) &
0.2054 (74.3\%) & $-$0.0046 & $-$0.0013 \\
512, 50 & 2027 & 0.6773 & 0.2872 & 0.1428 (49.7\%) & 0.1510 (52.6\%) &
0.2139 (74.5\%) & $-$0.0062 & +0.0013 \\
512, 50 & 4242 & 0.6971 & 0.2880 & 0.1333 (46.3\%) & 0.1396 (48.5\%) &
0.2061 (71.6\%) & $-$0.0068 & $-$0.0015 \\
2048, 300 & 1337 & 0.3784 & 0.1305 & 0.0795 (60.9\%) & 0.0867 (66.4\%) &
0.1070 (82.0\%) & $-$0.0015 & +0.0004 \\
2048, 300 & 2027 & 0.3653 & 0.1261 & 0.0753 (59.7\%) & 0.0831 (65.9\%) &
0.1036 (82.2\%) & $-$0.0015 & $-$0.0003 \\
2048, 300 & 4242 & 0.3629 & 0.1241 & 0.0755 (60.8\%) & 0.0822 (66.2\%) &
0.1030 (83.0\%) & $-$0.0015 & $-$0.0005 \\
2048, 1,000 & 1337 & 0.7019 & 0.0609 & 0.0395 (65.0\%) & 0.0426 (70.0\%)
& 0.0505 (83.0\%) & $-$0.0004 & +0.0003 \\
2048, 1,000 & 2027 & 0.7344 & 0.0578 & 0.0333 (57.6\%) & 0.0401 (69.4\%)
& 0.0465 (80.5\%) & $-$0.0003 & $-$0.0002 \\
\end{longtable}
}

The half-dose share (65--68\% of an input--output gap, Table C18) and
the full-dose share (about 60\% of keep minus clear) have different
denominators and are not comparable.

\textbf{The optimizer gap after clearing both.} Table C20 compares Muon
and AdamW with both first moments cleared at the switch, at the Python
loss AdamW reaches after 50 updates (Muon interpolated at its first
crossing; retrospective).

\emph{Table C20. Width 2048, both optimizers cleared. Web loss at the
switch and at matched Python loss.}

{\def\LTcaptype{none} 
\begin{longtable}[]{@{}
  >{\raggedright\arraybackslash}p{(\linewidth - 10\tabcolsep) * \real{0.1667}}
  >{\raggedright\arraybackslash}p{(\linewidth - 10\tabcolsep) * \real{0.1667}}
  >{\raggedright\arraybackslash}p{(\linewidth - 10\tabcolsep) * \real{0.1667}}
  >{\raggedright\arraybackslash}p{(\linewidth - 10\tabcolsep) * \real{0.1667}}
  >{\raggedright\arraybackslash}p{(\linewidth - 10\tabcolsep) * \real{0.1667}}
  >{\raggedright\arraybackslash}p{(\linewidth - 10\tabcolsep) * \real{0.1667}}@{}}
\toprule\noalign{}
\begin{minipage}[b]{\linewidth}\raggedright
Seed
\end{minipage} & \begin{minipage}[b]{\linewidth}\raggedright
Matched Python loss
\end{minipage} & \begin{minipage}[b]{\linewidth}\raggedright
Muon web loss
\end{minipage} & \begin{minipage}[b]{\linewidth}\raggedright
AdamW web loss
\end{minipage} & \begin{minipage}[b]{\linewidth}\raggedright
Excess rise
\end{minipage} & \begin{minipage}[b]{\linewidth}\raggedright
Absolute gap
\end{minipage} \\
\midrule\noalign{}
\endhead
\bottomrule\noalign{}
\endlastfoot
1337 & 1.7470 & 3.2458 $\to$ 3.3583 & 3.2773 $\to$ 3.3286 & +0.0612 & +0.0297 \\
2027 & 1.7590 & 3.2410 $\to$ 3.3406 & 3.2684 $\to$ 3.3172 & +0.0508 & +0.0234 \\
4242 & 1.7575 & 3.2438 $\to$ 3.3489 & 3.2942 $\to$ 3.3487 & +0.0506 & +0.0002 \\
\end{longtable}
}

At width 512 the matched-progress excess is $-$0.0173, $-$0.0203 and
+0.0228.

\subsection{Lower momentum at the switch, every
seed}\label{lower-momentum-every-seed}

\emph{Table C21. Width 512. Constant rate: I50 of the web loss / code
loss over updates 110--300. Anneal: web loss / code loss at the
endpoint.}

{\def\LTcaptype{none} 
\small
\begin{longtable}[]{@{}lccc@{}}
\toprule\noalign{}
Arm & seed 1337 & seed 2027 & seed 4242 \\
\midrule\noalign{}
\endhead
\bottomrule\noalign{}
\endlastfoot
\multicolumn{4}{@{}l}{\emph{Constant rate}} \\
0.95 retained & 0.672 / 1.675 & 0.696 / 1.680 & 0.720 / 1.673 \\
0.95 cleared & 0.382 / 1.671 & 0.407 / 1.675 & 0.413 / 1.669 \\
0.90 retained & 0.405 / 1.650 & 0.425 / 1.653 & 0.439 / 1.647 \\
0.90 cleared & 0.307 / 1.649 & 0.327 / 1.652 & 0.333 / 1.646 \\
0.80 retained & 0.275 / 1.642 & 0.295 / 1.647 & 0.304 / 1.639 \\
0.80 cleared & 0.247 / 1.641 & 0.264 / 1.646 & 0.273 / 1.639 \\
\multicolumn{4}{@{}l}{\emph{300-update anneal}} \\
0.95 retained & 4.697 / 1.542 & 4.710 / 1.547 & 4.703 / 1.541 \\
0.95 cleared & 4.596 / 1.538 & 4.599 / 1.541 & 4.589 / 1.537 \\
0.80 retained & 4.431 / 1.562 & 4.450 / 1.566 & 4.444 / 1.560 \\
0.80 cleared & 4.420 / 1.561 & 4.434 / 1.566 & 4.431 / 1.560 \\
0.80 for 100 updates & 4.509 / 1.545 & 4.530 / 1.549 & 4.519 / 1.544 \\
0.95, LR $\times 0.7$ & 4.565 / 1.563 & 4.584 / 1.565 & 4.587 / 1.561 \\
0.95, LR $\times 0.5$ & 4.480 / 1.589 & 4.499 / 1.591 & 4.506 / 1.587 \\
0.95, LR $\times 0.7$ for 100 & 4.597 / 1.548 & 4.617 / 1.551 & 4.610 / 1.547 \\
0.95, LR $\times 0.5$ for 100 & 4.538 / 1.555 & 4.560 / 1.558 & 4.557 / 1.554 \\
\end{longtable}
}

\emph{Table C22. Holding $\beta=0.95$ to the distance travelled at
$\beta=0.8$: web loss / code loss over updates 110--300, width 512,
constant rate.}

{\def\LTcaptype{none} 
\small
\begin{longtable}[]{@{}lccc@{}}
\toprule\noalign{}
Arm & seed 1337 & seed 2027 & seed 4242 \\
\midrule\noalign{}
\endhead
\bottomrule\noalign{}
\endlastfoot
0.95 cleared & 4.943 / 1.671 & 4.956 / 1.675 & 4.934 / 1.669 \\
0.95 cleared, distance held & 4.620 / 1.699 & 4.631 / 1.704 & 4.626 / 1.696 \\
0.80 cleared & 4.606 / 1.641 & 4.628 / 1.646 & 4.612 / 1.639 \\
0.95 retained & 5.037 / 1.675 & 5.056 / 1.680 & 5.029 / 1.673 \\
0.95 retained, distance held & 4.624 / 1.699 & 4.638 / 1.703 & 4.633 / 1.695 \\
0.80 retained & 4.617 / 1.642 & 4.641 / 1.647 & 4.625 / 1.639 \\
\end{longtable}
}

\emph{Table C23. Lower momentum on SmolLM2-360M: old-source loss /
new-source loss 300 updates after the boundary.}

{\def\LTcaptype{none} 
\small
\begin{longtable}[]{@{}lcc@{}}
\toprule\noalign{}
Arm after the boundary & stream 8128 & stream 9967 \\
\midrule\noalign{}
\endhead
\bottomrule\noalign{}
\endlastfoot
Switch, 0.95 retained & 2.4535 / 1.3219 & 2.4539 / 1.3088 \\
Switch, 0.95 cleared & 2.4151 / 1.3217 & 2.4117 / 1.3083 \\
Switch, 0.80 retained & 2.3926 / 1.3147 & 2.3928 / 1.3050 \\
Switch, 0.80 cleared & 2.3910 / 1.3146 & 2.3913 / 1.3051 \\
Continue, 0.95 retained & 2.3631 / 1.3795 & 2.3629 / 1.3764 \\
Continue, 0.95 cleared & 2.3625 / 1.3787 & 2.3625 / 1.3753 \\
Continue, 0.80 retained & 2.3577 / 1.3744 & 2.3580 / 1.3706 \\
Continue, 0.80 cleared & 2.3578 / 1.3743 & 2.3581 / 1.3705 \\
\end{longtable}
}

\emph{Table C24. Two further seeds, width 512. Constant rate: I50 of the
web loss / code loss over updates 110--300. Anneal: web loss / code loss
at the endpoint.}

{\def\LTcaptype{none} 
\small
\begin{longtable}[]{@{}lcc@{}}
\toprule\noalign{}
Arm & seed 1234 & seed 3407 \\
\midrule\noalign{}
\endhead
\bottomrule\noalign{}
\endlastfoot
\multicolumn{3}{@{}l}{\emph{Constant rate}} \\
0.95 retained & 0.672 / 1.672 & 0.742 / 1.672 \\
0.95 cleared & 0.415 / 1.669 & 0.408 / 1.669 \\
0.80 retained & 0.286 / 1.639 & 0.308 / 1.640 \\
0.80 cleared & 0.260 / 1.639 & 0.272 / 1.640 \\
\multicolumn{3}{@{}l}{\emph{300-update anneal}} \\
0.95 retained & 4.680 / 1.541 & 4.695 / 1.542 \\
0.95 cleared & 4.566 / 1.537 & 4.576 / 1.536 \\
0.80 retained & 4.424 / 1.561 & 4.432 / 1.562 \\
0.80 cleared & 4.412 / 1.560 & 4.415 / 1.561 \\
\end{longtable}
}

\emph{Table C25. Lower momentum where clearing's benefit fades: endpoint
web loss / code loss, width 512.}

{\def\LTcaptype{none} 
\small
\begin{longtable}[]{@{}lccc@{}}
\toprule\noalign{}
Arm & seed 1337 & seed 2027 & seed 4242 \\
\midrule\noalign{}
\endhead
\bottomrule\noalign{}
\endlastfoot
\multicolumn{4}{@{}l}{\emph{3,000-update anneal, code only}} \\
0.95 retained & 5.787 / 1.192 & 5.804 / 1.195 & 5.783 / 1.191 \\
0.95 cleared & 5.790 / 1.192 & 5.800 / 1.193 & 5.784 / 1.191 \\
0.80 retained & 5.656 / 1.214 & 5.664 / 1.214 & 5.652 / 1.211 \\
\multicolumn{4}{@{}l}{\emph{300-update anneal, a quarter of each batch web text}} \\
0.95 retained & 3.952 / 1.607 & 3.958 / 1.612 & 3.957 / 1.609 \\
0.95 cleared & 3.949 / 1.605 & 3.955 / 1.609 & 3.954 / 1.607 \\
0.80 retained & 3.909 / 1.626 & 3.915 / 1.628 & 3.913 / 1.624 \\
\end{longtable}
}

\emph{Table C26. Constant learning rate for all parameter groups: web loss / code loss averaged over updates 200--300, width 512.}

{\def\LTcaptype{none} 
\small
\begin{longtable}[]{@{}lccc@{}}
\toprule\noalign{}
Arm & seed 1337 & seed 2027 & seed 4242 \\
\midrule\noalign{}
\endhead
\bottomrule\noalign{}
\endlastfoot
Base rate, 0.95 cleared & 5.106 / 1.634 & 5.113 / 1.636 & 5.083 / 1.629 \\
Base rate, 0.80 retained & 4.744 / 1.599 & 4.767 / 1.604 & 4.748 / 1.597 \\
0.45 of base, 0.95 cleared & 4.460 / 1.630 & 4.464 / 1.633 & 4.466 / 1.629 \\
0.45 of base, 0.80 retained & 4.322 / 1.653 & 4.335 / 1.657 & 4.340 / 1.650 \\
0.13 of base, 0.95 cleared & 4.135 / 1.845 & 4.148 / 1.850 & 4.149 / 1.844 \\
0.13 of base, 0.80 retained & 4.095 / 1.898 & 4.111 / 1.903 & 4.110 / 1.899 \\
\end{longtable}
}

\emph{Table C27. When to restore $\beta=0.95$: web loss / code loss at the endpoint of the 300-update anneal, width 512.}

{\def\LTcaptype{none} 
\small
\begin{longtable}[]{@{}lccc@{}}
\toprule\noalign{}
Arm & seed 1337 & seed 2027 & seed 4242 \\
\midrule\noalign{}
\endhead
\bottomrule\noalign{}
\endlastfoot
Clearing at 0.95 & 4.596 / 1.538 & 4.599 / 1.541 & 4.589 / 1.537 \\
0.80 for 100 updates & 4.509 / 1.545 & 4.530 / 1.549 & 4.519 / 1.544 \\
0.80 for 180 updates & 4.460 / 1.557 & 4.477 / 1.561 & 4.470 / 1.556 \\
0.80 throughout & 4.431 / 1.562 & 4.450 / 1.566 & 4.444 / 1.560 \\
\end{longtable}
}

\pagebreak[4]
\emph{Table C28. Width 512. $R$ is the joint Frobenius norm of the Muon
matrices at the switch. After clearing and 300 constant-rate updates,
we report net displacement $D$ divided by $R$ / web-loss rise / code loss.}

{\def\LTcaptype{none} 
\small
\begin{longtable}[]{@{}lccc@{}}
\toprule\noalign{}
$\beta$ & seed 1337 & seed 2027 & seed 4242 \\
\midrule\noalign{}
\endhead
\bottomrule\noalign{}
\endlastfoot
Norm after 0.95 / 0.90 / 0.80 & 208.2 / 142.8 / 100.7 & 208.1 / 142.7 / 100.8 & 208.7 / 143.0 / 100.9 \\
\midrule
0.95 throughout & 0.378 / 1.320 / 1.582 & 0.378 / 1.349 / 1.589 & 0.377 / 1.333 / 1.583 \\
0.90 throughout & 0.372 / 1.338 / 1.576 & 0.371 / 1.348 / 1.577 & 0.372 / 1.314 / 1.576 \\
0.80 throughout & 0.349 / 1.346 / 1.564 & 0.349 / 1.328 / 1.581 & 0.349 / 1.369 / 1.567 \\
0.95, then 0.80 at the switch & 0.195 / 0.953 / 1.559 & 0.195 / 0.984 / 1.565 & 0.195 / 0.969 / 1.558 \\
\end{longtable}
}

\section{Practitioner checklist}\label{practitioner-checklist}

This summarizes the evidence for Muon users; each item points to its
source.

\begin{itemize}
\tightlist
\item
  \textbf{When to clear.} At every known point where a data source is
  removed or sharply reduced, set the Muon momentum buffers to zero and
  keep the AdamW states and the learning-rate schedule (Algorithm 1). Do
  not reset AdamW's second moment: a full reset raised both losses at
  width 2048 (Section 5.2).
\item
  \textbf{If the switch is noticed late.} Clearing 10 updates late kept
  97--99\% of the benefit at width 2048 and 104--115\% on SmolLM2-360M;
  30 updates late kept 64--69\% and 70--81\%. Zero the whole buffer
  rather than subtracting only the pre-switch part (Section 5.3).
\item
  \textbf{Gradual changes.} If a source is phased out over many updates,
  clear once the change is complete; clearing at its start helped little
  (Section 5.6).
\item
  \textbf{With replay.} Replaying old data is more effective than
  clearing. Clearing adds 0.029 on top of light replay (3 of 64
  sequences, width 2048) but only 0.002 on top of heavy replay (8 of 32,
  SmolLM2-360M).
\item
  \textbf{When to expect little.} The benefit shrinks when much of the
  old source is retained (16 of 64 sequences: 0.008--0.009), with long
  anneals (3,000 updates: 0.031), and when the new source is close to
  the old one (WikiText-103 after web text: 0.002--0.016) (Appendix
  C.4).
\item
  \textbf{Do not halve the buffer instead of clearing it.} A one-time
  halving of the stored momentum leaves more than half of the damage
  (Section 5.4).
\item
  \textbf{Lowering $\beta$.} Switching $\beta$ from 0.95 to 0.8 at the
  boundary forgets less than clearing. Over a whole 300-update anneal it
  cost about 0.024 of new-source loss at width 512 and nothing on
  SmolLM2-360M; used for the first 100 updates only, it cost under 0.01
  (width 512). A lower $\beta$ from the start of training does not have
  this effect. Under a 3,000-update anneal or with a quarter replay (width
  512) it still forgot less than clearing, for about 0.02 of new-source
  loss (Section 5.5). The cost appears at low learning rates, so restore
  $\beta$ early in an anneal.
\item
  \textbf{AdamW.} Clearing AdamW's first moment also helps, but its
  switch-specific benefit is smaller than Muon's (Section 5.2).
\end{itemize}

\end{document}